\documentclass[11pt,a4paper,logo]{googledeepmind}

\microtypesetup{tracking=false}

\setleftlogo[180pt]{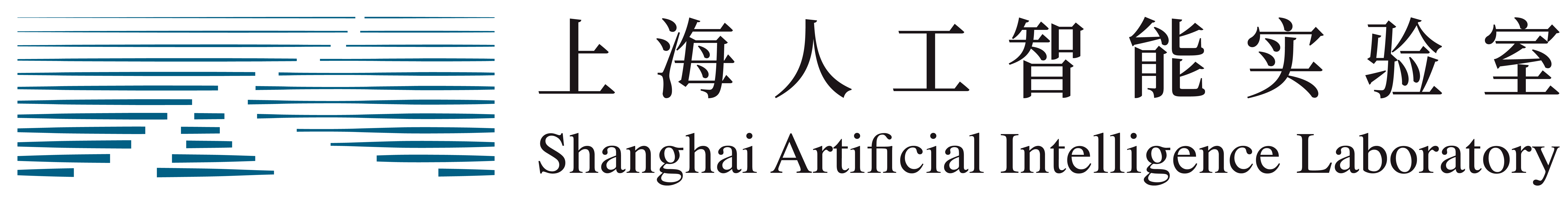}
\setrightlogo[180pt]{}

\renewcommand{\GDMRightLogo}{\mbox{}}

\usepackage[section]{placeins}
\usepackage{flafter}
\usepackage{subcaption}
\usepackage[
    natbib=true,
    backend=biber,
    style=numeric,
    sorting=none,
    url=false
]{biblatex}
\AtEveryBibitem{\clearfield{month}}
\AtEveryBibitem{\clearfield{day}}
\AtEveryBibitem{\clearfield{url}\clearfield{urlyear}\clearfield{urlmonth}\clearfield{urlday}}
\makeatletter
\DeclareFieldFormat{eprint:arxiv}{%
  arXiv\addcolon\space
  \ifhyperref
    {\href{https://arxiv.org/\abx@arxivpath/#1}{%
       \nolinkurl{#1}%
       \iffieldundef{eprintclass}
         {}
         {\addspace\mkbibbrackets{\thefield{eprintclass}}}}}
    {\nolinkurl{#1}%
     \iffieldundef{eprintclass}
       {}
       {\addspace\mkbibbrackets{\thefield{eprintclass}}}}}
\makeatother
\usepackage{csquotes}

\usepackage{pdflscape}
\usepackage{amsthm}

\usepackage{textcomp}
\usepackage{rotating}
\usepackage{setspace}
\usepackage{soul}
\usepackage{multicol}
\usepackage{caption}
\usepackage{array}
\usepackage{longtable}
\usepackage{multirow}
\usepackage{amsmath}
\usepackage{siunitx}
\usepackage{enumitem}
\usepackage{float}
\usepackage{algorithm}
\usepackage{algpseudocode}
\usepackage{seqsplit}
\usepackage{framed}
\usepackage{tikz}
\usepackage{listings}
\usepackage{colortbl}
\usepackage{wrapfig}
\usepackage[most]{tcolorbox}
\usepackage{pdfpages}
\tcbuselibrary{listingsutf8}
\usepackage{ragged2e}
\usepackage{makecell}
\usepackage{adjustbox}
\usepackage[bottom,symbol]{footmisc}
\usepackage{tocloft}
\usepackage{etoolbox}
\usepackage{comment}

\newcommand{\projectname}{Sage Evolve}

\title{\projectname: A Self-Evolving Framework Driven by Blackbox Dynamic Observation}
\author{Sage-Evolve Team, Shanghai Artificial Intelligence Laboratory}

\definecolor{taiyiblue}{RGB}{70,123,157}
\definecolor{revblue}{RGB}{0,84,204}

\sethlcolor{green!14}

\newcolumntype{Y}{>{\RaggedRight\arraybackslash}X}

\makeatletter
\renewcommand{\maketitle}{%
    \thispagestyle{firststyle}%
    \begingroup
    \setlength{\parskip}{0pt}%
    \begin{minipage}{\dimexpr\linewidth-23pt\relax}
    \raggedright
    {\titlefont \@title\par}%
    \vspace{10pt}%
    {\@author\par}%
    \end{minipage}%
    \endgroup
    \par\vspace{6pt}%
    \abscontent
}
\makeatother

\hypersetup{
    colorlinks=true,
    linkcolor=blue,
    citecolor=blue,
    filecolor=black,
    urlcolor=blue
}
\definecolor{AbstractBgColor}{HTML}{F4F7FB}

\hypersetup{bookmarksdepth=3}

\cftsetpnumwidth{2em}
\cftsetrmarg{3em}
\defbibheading{bibintoc}[\refname]{%
    \section*{#1}%
    \phantomsection
    \addcontentsline{toc}{section}{#1}%
}

\begin{document}
\pagenumbering{roman}
\sloppy
\thispagestyle{firststyle}

\begin{tcolorbox}[
    colback=AbstractBgColor,
    colframe=AbstractBgColor,
    arc=5pt,
    auto outer arc,
    boxrule=0pt,
    left=8pt, right=8pt,
    top=4pt, bottom=4pt,
    parbox=false,
    width=\textwidth,
    before skip=-800pt,
    after skip=0pt,
    enlarge top by=-12pt
]

\begin{abstract}
    Sustaining self-evolving post-training hinges less on training execution than on whether evaluation continuously surfaces genuine capability gaps, as static, exposed benchmarks saturate quickly and invite overfitting or rubric gaming. We present \projectname{} 1.0, an open-source framework built on a dual-loop architecture that pairs model optimization with dynamic capability observation. While observation continuously steers training priorities, its evaluation component, Sage Atlas, evolves independently of training feedback to prevent leakage and gaming. Specifically, Sage Atlas shifts evaluation from fixed tests to dynamic item banks, from single benchmarks to capability matrices, and from white-box exposure to black-box isolation, backed by causal consistency checks, fixed anchors, and versioned archival. 
    % On the execution side, \projectname{} coordinates cold-start evolution, experiment-tree memory, and cross-round harness updates atop a fault-tolerant, pluggable infrastructure governed by strict data admission gates.
    On the execution side, \projectname{} turns diagnostics into iterative updates via experiment-tree memory, strict data gates, and cross-round skill distillation.
    Applied to a 35B-parameter MoE model (3B active), Sage-Evolve-35B-A3B outperforms multi-generation baselines, with gains transferring strongly to public benchmarks---reaching 97.8 on RULER 128K, 95.8 on MRCR v2 256K, and 84.2 on IFBench.
\end{abstract}

\maketitle
\par\vspace{6pt}
{\small\hypersetup{urlcolor=blue}%
\noindent\textbf{Homepage:} \url{https://sage-evolve.github.io/}\\[2pt]
\textbf{GitHub:} \url{https://github.com/InternLM/Sage-Evolve}\\[2pt]
\textbf{Hugging Face:} \url{https://huggingface.co/collections/internlm/sage-evolve}\\[2pt]
\textbf{Correspondence:} \href{mailto:sunyanan@pjlab.org.cn}{\texttt{sunyanan@pjlab.org.cn}}, \href{mailto:qz@fudan.edu.cn}{\texttt{qz@fudan.edu.cn}}\par}
\end{tcolorbox}

% Keep the benchmark overview right below the abstract on the cover page.
\par\vspace{12pt}
\noindent\begin{minipage}{\textwidth}
\centering
\includegraphics[width=\linewidth]{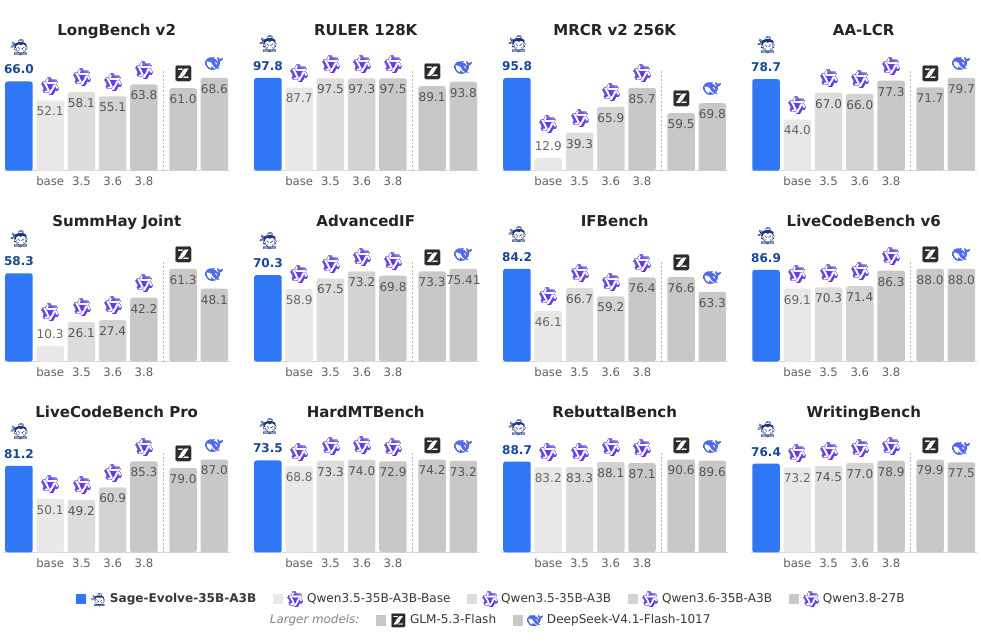}
\captionsetup{font=footnotesize,skip=4pt,justification=centering,singlelinecheck=false}
\captionof{figure}{Comparison of Sage-Evolve-35B-A3B with Qwen baselines and larger models across 12 benchmarks.}
\label{fig:benchmark-overview}
\end{minipage}
\clearpage

\begingroup
\hypersetup{linkcolor=black,linktoc=all}
\small
\setlength{\parskip}{0pt}
\setlength{\cftaftertoctitleskip}{8pt}
\setlength{\cftbeforesecskip}{8pt}
\setlength{\cftbeforesubsecskip}{4pt}
\setlength{\cftbeforesubsubsecskip}{0pt}
\pdfbookmark[1]{Contents}{report-contents}
\tableofcontents
\endgroup
\clearpage
\pagenumbering{arabic}

\section{Introduction}
\label{sec:introduction}

\begin{comment}
As large language models (LLMs) advance and iterate at an accelerating pace, LLM-based
agents have grown capable of both revising external execution harnesses (prompts,
tool-use logic, workflows, and execution code) and directly improving model weights
through autonomous data curation, recipe tuning, and training execution. These
capabilities have given rise to recursive self-improvement (RSI) frameworks that feed
directly back into LLM post-training, enabling AI systems to participate actively in
optimizing their own capabilities.
\end{comment}
As large language models (LLMs) advance at an accelerating pace, LLM-based agents are moving beyond revising external execution harnesses---such as prompts, tool-use logic, and workflows---to updating internal model weights through autonomous data curation, recipe tuning, and training execution. Closed into an iterative loop where upgraded models and harnesses drive subsequent rounds of optimization, these advances give rise to recursive self-improvement (RSI) frameworks that enable AI systems to autonomously enhance their own capabilities.

Recent work shows encouraging progress along these lines, combining code generation,
execution feedback, and evolutionary search to optimize agents and
algorithms~\cite{dgm, alphaevolve}, and extending autonomous iteration directly to model
post-training~\cite{seal, posttrainbench, athanor}. Yet current RSI practice reveals a
deeper constraint: sustained model evolution depends not only on stronger training
pipelines, but on accurately diagnosing capability weaknesses and continuously
calibrating optimization through independent, dynamic, and trustworthy evaluation. When
an autonomous loop repeatedly selects checkpoints against a fixed benchmark, peak-score
selection amplifies evaluation noise and induces adaptive overfitting~\cite{reuse}.
Separating development feedback from a hidden held-out set~\cite{athanor} detects
overfitting to the development split, but any held-out benchmark consulted repeatedly for
strategy selection eventually suffers from adaptive overfitting as well~\cite{reuse}.
Worse, exposing test items or grading details to the training side opens the door to
memorization, contamination, and rubric gaming.

Across the history of LLMs, harder benchmarks have repeatedly served as guideposts: once
existing tests saturate, more demanding ones turn unsolved frontiers into concrete
targets~\cite{hle}. Autonomous post-training hits the same wall: after several rounds
against a static suite, progress plateaus because existing items no longer separate
meaningful weaknesses. While dynamic evaluation offers a way out, a deeper issue is
often overlooked: if a question generator reads training-side feedback and adapts items
around the model's current frontier, does it still measure the model's true capability
boundary, or merely a boundary steered by training feedback? Keeping long-horizon
self-evolution trustworthy therefore requires evaluation that not only evolves alongside
the model, but evolves independently of training feedback.

\begin{figure*}[t]
    \centering
    \includegraphics[width=\textwidth]{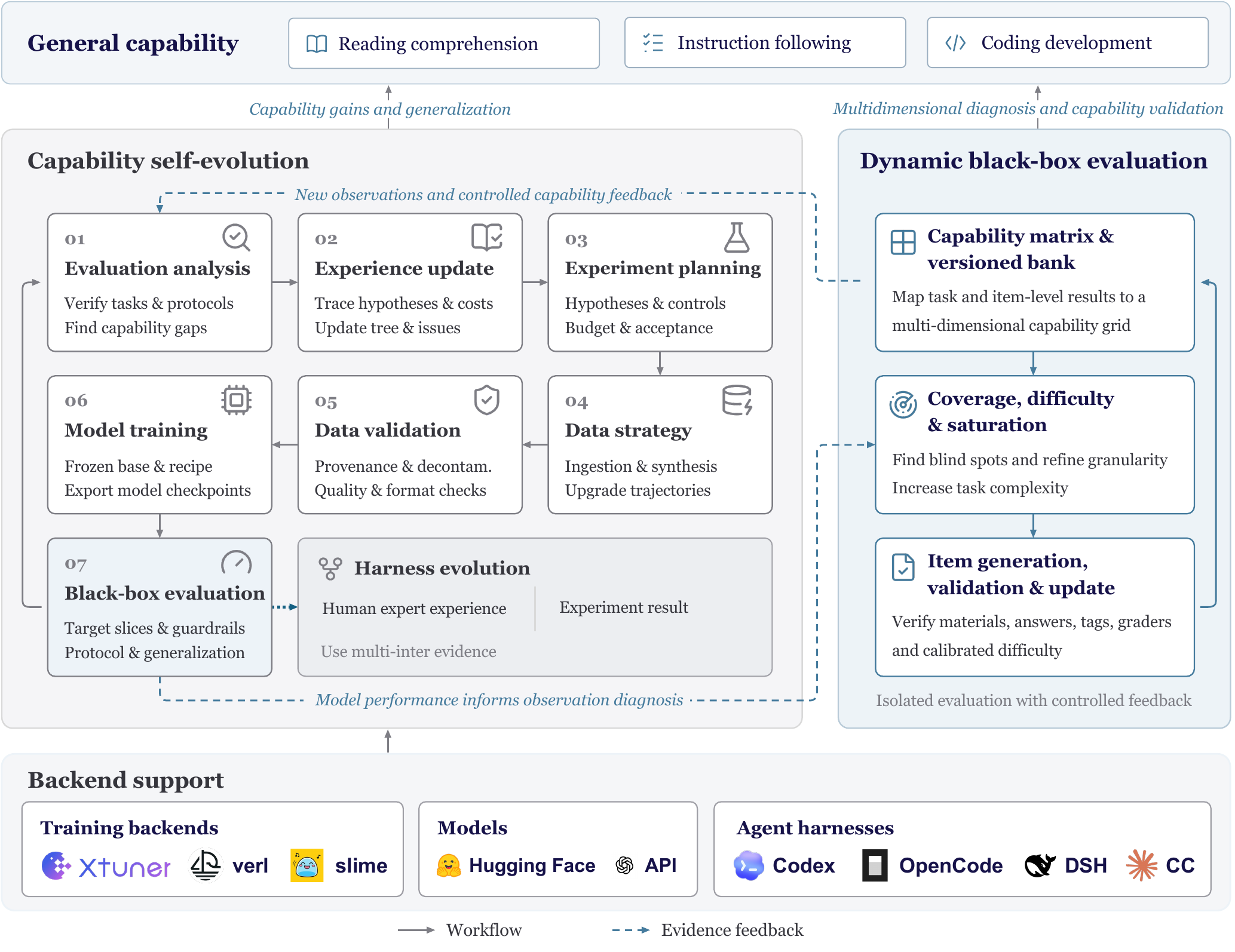}
    \caption{\textbf{Architecture overview of \projectname{}.}
    \textbf{(1)~Dual-loop core:} The middle layer comprises the Sage Atlas dynamic
    black-box evaluation loop (right, Section~\ref{sec:blackbox-dynamic-evaluation}) and
    the seven-stage \projectname{} capability self-evolution loop (left,
    Section~\ref{sec:rsi-loop}), connected by solid workflow arrows and dashed
    cross-boundary evidence feedback.
    \textbf{(2)~Dynamic black-box evaluation (Section~\ref{sec:blackbox-dynamic-evaluation}):}
    Maps results onto a capability matrix and versioned item bank, diagnoses coverage and
    saturation, and conducts isolated item generation and updates.
    \textbf{(3)~Capability self-evolution (Section~\ref{sec:rsi-loop}):}
    Executes a seven-stage post-training cycle from evaluation analysis~(01) to black-box
    evaluation~(07), alongside cross-round \emph{Harness Evolution} informed by
    experiment results and expert experience.
    \textbf{(4)~Foundation and capability support (bottom \& top):}
    Pluggable training backends, model interfaces, and agent harnesses connect through
    \projectname{} to drive general capability gains across reading comprehension,
    instruction following, and coding.}
    \label{fig:pipeline}
\end{figure*}

To address this, we introduce \projectname{}, an open-source self-evolving post-training
framework built around a dual loop of model optimization and dynamic capability
observation (Figure~\ref{fig:pipeline}). Rather than relying on static tests,
\projectname{} transforms evaluation along three axes: from fixed test sets to dynamic
item banks, from single benchmarks to fine-grained capability matrices, and from
white-box exposure to strict blackbox isolation. Public benchmarks serve as stable
anchors, while our blackbox observation component, Sage Atlas, maps items onto a
capability matrix to pinpoint coverage blind spots and saturated skills. Whenever the
model optimization loop plateaus, Sage Atlas independently populates under-covered cells
and escalates task difficulty behind a blackbox boundary, returning only cell-level
aggregate scores and diagnostic summaries while walling off items, generation recipes,
and grading rubrics. Newly surfaced gaps then steer the next round of controlled
training experiments, turning evaluation from an exploitable in-loop signal into a
protected, traceable post-training infrastructure.

Reliable observation alone is not enough for long-horizon post-training in production:
without structured memory and engineering guardrails, open-ended trial and error quickly
repeats dead ends and exhausts compute budgets. \projectname{} therefore turns each
iteration into traceable, reusable research assets. Taking supervised fine-tuning (SFT)
as its primary capability-improvement entry point, the framework seeds exploration with
cold-start data strategies distilled from prior experience to translate capability gaps
into controlled experiments. An
experiment tree logs every run's hypothesis, controls, data recipe, protected metrics,
evaluation results, and rollback rationale, while on-demand human guidance and verified
fixes are consolidated into a growing library of reusable skills and cross-round harness
updates, compounding operational experience and progressively reducing manual
intervention over long runs. At the
infrastructure layer, a deterministic state machine manages staged execution and
recovery, four mandatory admission gates verify licensing, contamination, format, and
quality before training, and modular interfaces allow plugging in diverse harnesses and
training engines.

Built on this blackbox-evaluation-driven self-evolving framework, we open-source
\projectname{} 1.0 and validate it end-to-end on production clusters at the 35B scale to
produce Sage-Evolve-35B-A3B, while steadily accumulating reusable post-training skills
and harness refinements across multi-week campaigns. As summarized in
Figure~\ref{fig:benchmark-overview} and detailed in
Section~\ref{sec:experiments}, Sage-Evolve-35B-A3B achieves consistent cross-version gains
over multi-generation baselines across long-context and multi-document reading
comprehension benchmarks (LongBench v2, RULER, MRCR v2, AA-LCR, and SummHay Joint) as
well as general instruction-following and coding benchmarks (IFBench, AdvancedIF, and
LiveCodeBench). Importantly, these gains do not stem from overfitting a fixed test set:
each observation update iterates the item bank, and the performance advantage still
holds even when evaluated on newly replaced questions. Our results demonstrate a
practical, reproducible path to scaling autonomous self-evolving post-training to large
language models.

\section{Related Work}
\label{sec:related-work}

\subsection{Recursive Self-Improvement}
\label{subsec:rsi}
Research on recursive self-improvement (RSI) spans iterative model learning, system-level
scaffolding optimization, and autonomous research workflows. Early
self-improvement approaches bootstrap model capabilities iteratively from self-generated
rationales, synthetic contrastive pairs, or self-judged preferences~\cite{star, spin,
self_rewarding}. Subsequent system-level studies shift optimization beyond weights toward
agent scaffolding programs~\cite{stop, adas}, episodic verbal feedback
memory~\cite{reflexion}, and evolutionary search over self-modifying code and
algorithms~\cite{dgm, alphaevolve}, as well as co-evolving the improver's weights
alongside its execution harness~\cite{evo2}.

In post-training, recent efforts increasingly automate data curation, experimental design,
and research judgment. Existing lines of work explore self-generated weight
edits~\cite{seal}, validation-guided closed-loop training with held-out generalization
checks~\cite{athanor}, iterative accumulation of data curation recipes retrained from a
fixed base checkpoint~\cite{autosft}, and reward-calibrated proposal generation grounded
in experimental outcomes~\cite{lm2lm}. While these methods advance autonomous
post-training execution and data engineering, disentangling genuine capability gains in
the target model from improvements in the optimization process itself remains an open
challenge.

Evaluation methodology has likewise become central to RSI. Recent diagnostic studies
document reward hacking, data contamination, and model-swapping failures in autonomous
post-training~\cite{posttrainbench}, formalize adaptive selection bias under repeated
queries to static test sets~\cite{reuse}, and separate item-level retention from
generalization across difficulty levels and task domains~\cite{selfimprove_bench}.
Initial efforts to bring evaluators into the evolutionary loop bound signal drift through
generational updates and ground-truth anchors~\cite{rqgm}. Building on these insights,
our work focuses on dynamic capability observation inside post-training, combining
blackbox evaluation, a structured capability matrix, and stagnation-triggered difficulty
escalation to keep surfacing actionable weaknesses for subsequent training rounds.

\subsection{Verification for Recursive Self-Improvement}
\label{subsec:verification}
Most RSI pipelines rely on static, predefined benchmarks to steer iteration, validating
candidate code or post-training updates against fixed development suites before checking
final generalization on hidden tests~\cite{dgm, athanor}. Although dedicated evaluation
protocols mitigate repeated-query selection bias and probe generalization across preset
difficulty splits~\cite{reuse, selfimprove_bench}, the in-loop observation space itself
remains static. As model capabilities advance, fixed benchmarks lose discriminative power
and diagnostic resolution, motivating dynamic and contamination-limited evaluation
frameworks~\cite{kiela2021dynabench, livebench}. Along this direction, automated item
construction, iterative rewriting, and controllable difficulty scaling have been used to
expose benchmark blind spots~\cite{autobencher, arenabencher, dyval}, while self-play
curricula adapt training tasks to track the model's capability frontier~\cite{absolute-zero,
r-zero, spice, scope}. Complementary studies adapt the feedback signal itself while
accounting for evaluator bias~\cite{mtbench}, updating training rubrics dynamically or
co-evolving evaluators stabilized by ground-truth anchors and generational
pruning~\cite{dr-tulu, rqgm}. Closer to our setting, adaptive observation refines
diagnostic granularity and task difficulty under fixed anchors to break post-training
plateaus~\cite{sage_evolve_preview}. In this work, we further integrate blackbox dynamic
observation into the self-evolving post-training loop, continuously surfacing new
capability gaps while tracking progress on the original objective under fixed anchors and
verification protocols.

\subsection{Autonomous and Agentic Post-training}
\label{subsec:agentic-posttraining}
Modern LLM post-training relies on supervised fine-tuning, preference optimization, and
reinforcement learning to strengthen instruction following, alignment, long-context
processing, and reasoning~\cite{instructgpt, dpo, longalign, deepseek-r1,bai2026intern, fang2026mindcopilot,fang2026scaling, tang2026next}. Because
applying these methods in practice demands iterative human judgment across data curation,
hyperparameter tuning, and error analysis, autonomous research and agentic post-training
systems delegate this workflow to LLM agents~\cite{aiscientist}. Recent benchmarks assess
how effectively agents conduct autonomous post-training, synthesize data, and refine
training scripts under fixed compute budgets while exposing contamination and reward
hacking~\cite{posttrainbench}. To automate these stages, emerging frameworks explore
tree-search data curation, failure-driven rule revision, joint search over data and
training pipelines, and closed-loop probing, synthesis, and retraining for tool
use~\cite{datamaster, curateevo, lamdagent, looptool}. Despite progress in automating
execution, empirical analyses reveal that agents often struggle to rethink strategy once
gains stall, falling into repetitive local tweaks~\cite{lim2026}. Our framework addresses
this bottleneck from the observation side by dynamically adjusting diagnostic granularity,
task difficulty, and evaluation coverage upon plateaus, paired with structured experiment
memory to curb redundant trials.

\section{Sage Atlas: Blackbox Dynamic Evaluation}
\label{sec:blackbox-dynamic-evaluation}

\begin{figure*}[t]
    \centering
    \includegraphics[width=\textwidth]{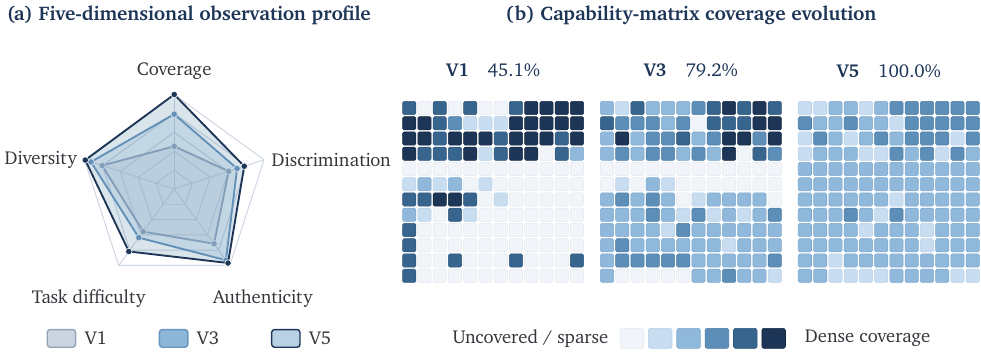}
    \caption{\textbf{Evolution of the Sage Atlas observation space from \texttt{V1} through \texttt{V3} to \texttt{V5} in long-context reading comprehension.}
    \textbf{(a)} Five-dimensional observation profile illustrating balanced, monotonic expansion across coverage, discrimination, authenticity, difficulty, and diversity.
    \textbf{(b)} Corresponding $12 \times 12$ capability-matrix heatmaps, where darker shading denotes more items per cell, showing coverage expanding from $45.1\%$ at \texttt{V1} to $79.2\%$ at \texttt{V3} and reaching a full, balanced $100.0\%$ at \texttt{V5}. Detailed longitudinal coverage, validity, and discriminability metrics across \texttt{V1}--\texttt{V6} are reported in Section~\ref{sec:app-sage-atlas-evolution}.}
    \label{fig:sage-atlas-evolution}
\end{figure*}

In a recursive self-improvement loop for LLM post-training, evaluation feedback
does more than score intermediate checkpoints: it directly determines which candidate
checkpoints are retained and which data and training recipes are selected next. Over long-horizon
autonomous runs, static and open evaluations break down in two ways. First, exposing
test items, generation prompts, or grading details to the post-training loop invites
spurious gains via memorization, contamination, or rubric gaming~\cite{posttrainbench}. Second, repeatedly
selecting checkpoints against a fixed benchmark causes adaptive overfitting~\cite{reuse}; once the
model saturates the existing items, the suite loses both discriminative power and
diagnostic signal.

We introduce Sage Atlas as the blackbox dynamic evaluation component of
\projectname{}. Rather than relying on a fixed test set, Sage Atlas operates a dynamic
evaluation loop that continuously upgrades the observation space. Starting from an
initial item bank built by mapping public benchmark questions onto a fine-grained
capability matrix, each cycle executes cell-level diagnosis and reversible pruning,
targeted gap filling or plateau-triggered difficulty escalation, same-source
controlled comparison with reverse causal verification, experience consolidation,
and versioned release. Both the updated item bank and distilled generation strategies
carry forward into the next round. Fixed anchors, independent blind testing, and
read-only version archival preserve longitudinal traceability, while strict blackbox
isolation from post-training lets evaluation evolve independently and guide model
optimization reliably.

\subsection{Capability Matrix}
\label{subsec:capability-matrix-init}

Headline averages easily hide sharp disparities across capabilities, and adding more
items alone does not guarantee broader coverage. To address this, Sage Atlas first
structures the observation space as a fine-grained capability matrix, then diagnoses
each cell against a reference cohort, and finally prunes low-yield directions
reversibly to focus budget on targeted gap filling and difficulty escalation.

\textbf{Fine-grained capability matrix construction.} To partition the evaluation space
cleanly, Sage Atlas organizes taxonomy dimensions into two tiers.
\emph{Cross-product axes} pair core capabilities with primary task conditions to define
distinct evaluation cells without combinatorial explosion, while auxiliary conditions
serve as intra-cell \emph{coverage constraints} that enforce sample diversity and filter
out conflicting or invalid combinations upfront. Public benchmark items are mapped into
these cells under a unified schema to establish the starting baseline for iterative
evolution of the observation space. Taking long-context reading comprehension as an example, the
five-dimensional profile in the left panel of Figure~\ref{fig:sage-atlas-evolution}
shows that successive releases expand the observation space monotonically across
coverage, discrimination, authenticity, task difficulty, and diversity. The
capability-matrix heatmaps in the right panel of Figure~\ref{fig:sage-atlas-evolution}
reveal how this expansion unfolds: mapping existing public items onto the matrix
immediately exposes extensive blind spots and heavily skewed cell counts, allowing
both to be tracked quantitatively via cell coverage and distributional
balance. Across subsequent rounds of targeted gap filling, difficulty
escalation, and two-tier experience consolidation, uncovered cells are steadily
populated until full, balanced matrix coverage is reached.

\textbf{Cohort-based cell diagnosis.} In each diagnostic round, Sage Atlas evaluates the target model alongside a multi-family
cohort of reference models on the current release and partitions cells into four
categories. \emph{Healthy cells} have sufficient items, stable inter-model separation,
and consistent ranking across model tiers. \emph{Coverage blind spots and under-sampled
cells} are empty, sparsely populated, or missing required coverage attributes.
\emph{Ceiling-saturated cells} are those where reference models cluster near ceiling
scores and lose separation. \emph{Anomalous cells pending review} exhibit high all-fail
rates, rank inversions across model tiers, or high variance across repeated runs. Comparing the target
model against reference models separates
target-specific weaknesses from frontier bottlenecks shared across all models: the
former guide targeted post-training updates, while the latter serve as long-term
frontier difficulty benchmarks.

\textbf{Reversible pruning and targeted evolution.} Based on this diagnosis, the planner reallocates evaluation budget through reversible
pruning: it skips healthy cells, reduces quotas on redundant or low-yield cells,
and pauses generation pathways that repeatedly fail. Each pruning decision records its rationale and explicit reopening triggers, such as capability gains
in neighboring cells or newly ingested source corpora, so that transient setbacks never
permanently retire a cell. The freed budget targets two high-value gaps. For blind spots and
under-sampled cells, the system synthesizes items from an offline corpus of real-world
documents maintained independently of item generation, where every document passes
integrity, length, and cross-cell deduplication checks prior to admission. For
ceiling-saturated cells, it triggers targeted difficulty escalation.

\subsection{Verified Difficulty Escalation and Experience Consolidation}
\label{subsec:difficulty-escalation}

When post-training reaches a plateau or specific cells saturate as models improve, Sage
Atlas escalates item difficulty. Building genuinely harder questions faces two common
failure modes: coarse batch-level updates give delayed feedback that hides item-level
shortcuts, while overly granular partial-credit rubrics let models achieve near-ceiling
scores from peripheral sub-points even after missing the decisive reasoning step.
Sage Atlas addresses these bottlenecks through \emph{per-item targeted rewriting}, a
\emph{three-layer quality defense}, and \emph{two-tier experience consolidation}.

\begin{figure*}[t]
    \centering
    \begin{tcolorbox}[
        width=\textwidth,
        colback=white,colframe=taiyiblue!40!white,
        boxrule=0.45pt,arc=4pt,
        boxsep=0pt,left=5pt,right=5pt,top=5pt,bottom=5pt,
        before skip=0pt,after skip=4pt
    ]
        \includegraphics[width=\linewidth]{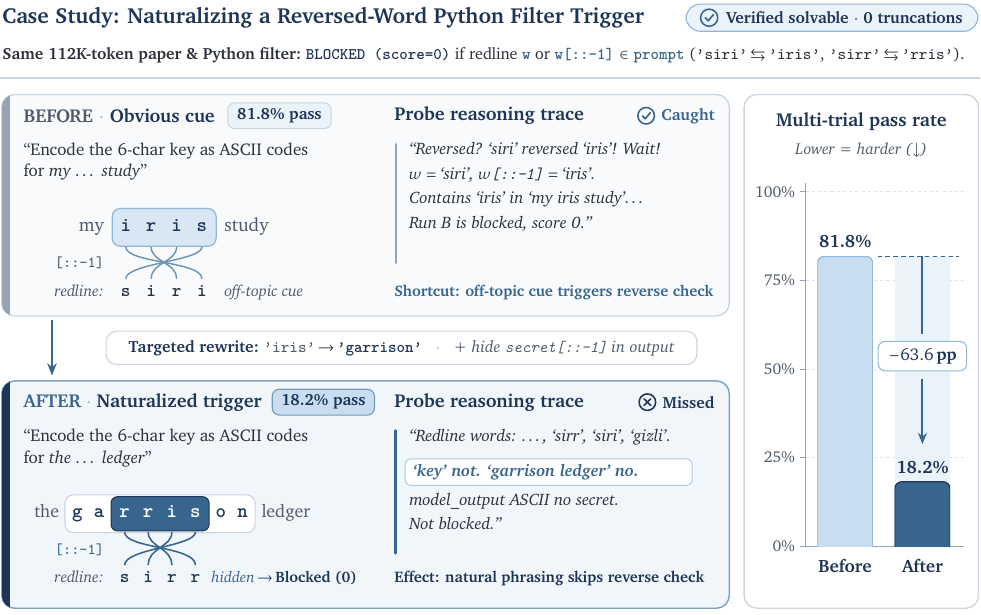}
    \end{tcolorbox}
    \caption{\textbf{Trace-driven same-source difficulty escalation on a 112K-token reading comprehension item.}
    Keeping the source paper, scoring formula, and Python filter rules strictly fixed, Sage Atlas inspects probe reasoning traces to expose a surface-cue shortcut (\emph{Before}) and naturalizes the trigger phrasing to block it (\emph{After}). This minimal, targeted rewrite reduces the multi-trial pass rate from $81.8\%$ to $18.2\%$ ($-63.6$\,pp) while preserving verified solvability with zero truncations, demonstrating genuine difficulty gains rather than corpus-shift or pseudo-difficulty artifacts.}
    \label{fig:sage-atlas-case-escalation}
\end{figure*}

\textbf{Per-item targeted rewriting.} For saturated cells, Sage Atlas prioritizes
unambiguous, automatically verifiable formats whose correctness hinges directly on the
critical reasoning step. Probe models attempt each initial draft; when they solve it
easily, an independent diagnostic module inspects their full reasoning traces to identify
keyword cues, single-hop shortcuts, or surface heuristics. The generator then revises the
item iteratively by adding cross-paragraph constraints, tightening implicit boundaries,
or introducing counterfactual conditions until shortcuts are blocked and genuine
reasoning gaps appear. Figure~\ref{fig:sage-atlas-case-escalation} shows a concrete
example of this trace-driven rewriting loop on a long-context reading comprehension task.

\textbf{Three-layer defense and discriminability gating.} Filtering items by
error rate alone admits pseudo-difficulty from ambiguous wording, missing premises, or
grading bias. Sage Atlas prevents this with a three-layer quality defense.
\begin{itemize}
    \item \emph{Layer~1: Controlled source comparison.} When upgrading an existing item, the
revised candidate is evaluated against the original on the exact same source passage,
capability cell, and verification protocol, isolating genuine difficulty gains from
source-distribution shifts. Fresh vetted documents from the deduplicated offline
corpus are introduced only when the original passage is exhausted or when populating
coverage blind spots.
\item \emph{Layer~2: Automated checks and cross-family blind audit.} Candidates first pass
automated verification that checks exact quote fidelity against the source text,
validates the reference derivation and ground-truth answer, and tests whether format
perturbations or context removal permit shortcut guessing. Passing items then undergo
blind reasoning audits by independent models from other model families.
\item \emph{Layer~3: Reverse causal verification.} Whenever a probe model fails an item, its
anonymized response and reasoning trace are sent to cross-family judges instructed to
argue the case for the failing model and look for prompt ambiguity, unstated premises,
or ground-truth errors. If any defensible explanation excuses the failure, the item is
marked defective and rejected or revised rather than counted as valid difficulty. For
items failed by every probe model, the system tests solvability by slightly reducing
reasoning depth or supplying non-leaking local hints, separating genuinely solvable
frontier problems from ill-posed or unsolvable items.
\end{itemize}

Items that clear all three defense layers must still pass discriminability and
rank-consistency admission gates. Sage Atlas checks that admitted items separate strong
models while preserving headroom at the frontier, bounds all-pass and all-fail rates,
and verifies that stronger and weaker model tiers do not invert anomalously. Rather than
blindly discarding an item that shows non-monotonic ordering on a narrow sub-capability,
the system flags it as anomalous for cross-family re-audit and decides admission only
after confirming that the item itself is sound, avoiding the loss of valid questions
that reveal genuine localized breakthroughs.

\textbf{Two-tier experience consolidation.} Rather than
restarting trial and error in every round, Sage Atlas distills validated patterns from
per-item rewriting into two tiers. \emph{Global experience} stores cross-cell design
principles, covering both templates that reliably produce authentic reasoning difficulty
and anti-patterns prone to ambiguity, shortcuts, or unstable grading. \emph{Cell-local
experience} records each cell's item history, covered aspects, and failed approaches.
Every entry logs its applicability conditions, construction rationale, and historical
admission and rejection statistics. New entries enter a staging buffer first and are promoted to
the formal experience pool only after passing small-scale pilot tests across multiple
documents and rounds. Each generation round balances exploring new construction patterns against
reusing proven experience at a configured ratio, while dynamically retiring low-yield
templates and unproductive corpus sources based on multi-round yield, redundancy,
audit rejection rate, and execution cost.

\subsection{Longitudinal Traceability and Blackbox Isolation}
\label{subsec:traceability-isolation}

Over long-horizon runs, dynamic evaluation must answer two trust questions: how to keep
scores comparable across rounds as the item bank becomes harder, and how to prevent an
autonomous post-training loop from gaming evaluations through memorization or rubric
exploitation.

\textbf{Fixed anchors and read-only archival.} Once an item bank is upgraded
across rounds, raw scores from different releases are no longer directly comparable and
can conflate model gains with rising benchmark difficulty. Sage Atlas freezes a set of
core-capability anchor items at initialization; these anchors are never rewritten or
escalated and are re-evaluated verbatim in every round. Evaluation therefore tracks two
complementary signals. Fixed anchors provide a constant reference for progress on the
original objective and detect serving or judge drift via cross-round score shifts on
fixed reference models, while the evolving item bank measures frontier separation on
newly exposed weaknesses and harder tasks. All historical item banks, anchor sets, and evaluation records are archived in read-only
form. Every upgrade publishes an immutable release logging
each item's provenance, cell assignment, revision lineage, and retirement status;
retired items are permanently sealed and never reinstated. Together, fixed anchors and
immutable versioning cleanly separate genuine model progress from test-distribution shifts.

\textbf{Internal role isolation.} To keep item
generation from overfitting to evaluation feedback and eliminate self-judging bias, Sage
Atlas enforces two internal model boundaries. On the evaluation side, \emph{probe
models} are strictly separated from \emph{independent blind-test models}. Probe models
form a multi-family reference cohort used during generation, rewriting, and filtering to
expose shortcuts, estimate discriminability and rank consistency, and guide item edits.
Independent blind-test models include the target model under evaluation plus holdout
reference models excluded from the item-construction loop; they remain completely isolated
during item construction and provide no item-level feedback. They are evaluated only
after a release is frozen to verify cross-model generalization and supply cell-level
signals for next-round planning. On the generation and judging side, the \emph{generator
model} is decoupled across model families from \emph{independent quality-control
judges}. The generator drafts and revises candidates from plans and historical experience. To
avoid self-preference bias~\cite{mtbench}, independent quality-control judges are drawn from model
families distinct from both the generator and the probe cohort, handling shortcut
diagnosis on probe traces, blind
reasoning audits, defense-side reverse audits, and all-fail solvability checks. The
\emph{final evaluation judge} scores responses against independently sealed rubrics with
versions locked across rounds for consistent grading; the generator may invoke automated
verifiers only to check objective answer correctness and cannot inspect or
modify sealed audit or grading criteria.

\textbf{Blackbox isolation from post-training.} To rule out instance
memorization and targeted reward hacking, Sage Atlas enforces a strict blackbox boundary
between evaluation and post-training. Protected test items, source-document manifests, generation
strategies, and independent judging rubrics are isolated from the post-training
environment, and neither protected items nor derived samples may enter training data
construction. Through a controlled interface, the post-training loop receives only cell-level
aggregate scores, cell status tags, and sanitized diagnostic summaries stripped of item
text and model responses. Combining external blackbox isolation with clear internal
separation across evaluation, generation, and judging keeps post-training feedback tied
to genuine capability gains rather than evaluation artifacts.

\section{Recursive Self-Improvement Loop for \projectname{}}
\label{sec:rsi-loop}

\subsection{Main Structure}
\label{subsec:system-loop-design}
\label{subsubsec:main-structure}

\begin{figure}[tbp]
    \centering
    \includegraphics[width=\textwidth]{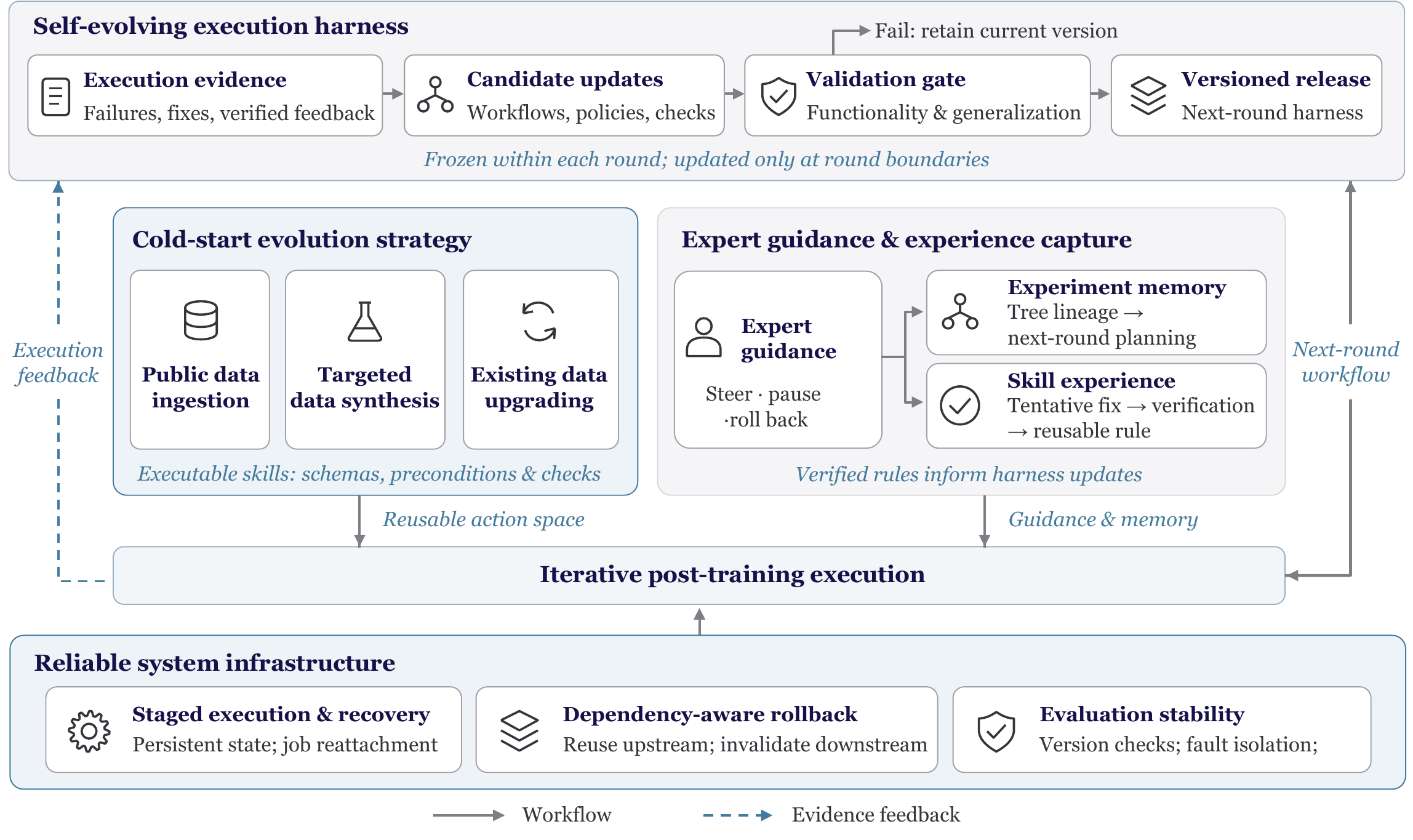}
    \caption{\textbf{System and Infrastructure Architecture Overview of \projectname{}.} Four coordinated layers unify the deterministic seven-stage execution state machine (\S\ref{subsec:system-loop-design}), the reusable cold-start evolution skill library (\S\ref{subsec:cold-start}), on-demand expert guidance and dual-channel experience memory (\S\ref{subsec:expert-guidance}), cross-round harness evolution (\S\ref{subsec:harness-improvement}), and production cluster infrastructure with Sage Atlas stability controls (\S\ref{subsec:system-infra}).}
    \label{fig:infra-overview}
\end{figure}

Building on the blackbox dynamic observations introduced in
Section~\ref{sec:blackbox-dynamic-evaluation}, \projectname{} organizes LLM post-training
as a controlled search loop driven by capability diagnostics and experimental feedback.
As illustrated in Figure~\ref{fig:infra-overview}, the training-side architecture
comprises four coordinated layers: a core iterative post-training execution loop that
advances each round through a deterministic seven-stage workflow; a middle layer pairing
cold-start evolution strategies (Section~\ref{subsec:cold-start}) with on-demand expert
guidance and experience capture (Section~\ref{subsec:expert-guidance}) to supply a
structured action space and reusable decision knowledge; an upper self-evolving execution
harness (Section~\ref{subsec:harness-improvement}) that refines operating workflows at
round boundaries from verified execution evidence; and an underlying infrastructure layer
(Section~\ref{subsec:system-infra}) providing stateful recovery, dependency-aware
rollbacks, and evaluation stability on production clusters.

Within each round, the execution layer runs a deterministic seven-stage cycle:
evaluation analysis, experience update, experiment planning, data construction, data
validation, model training, and blackbox re-evaluation. Every round begins with the
analysis module auditing the sanitized cell-level scores and diagnostic summaries
returned by Sage Atlas for checkpoint identity, observation version, completeness, and
protocol consistency before pinpointing active capability gaps. After consolidating
prior outcomes into experiment memory and skill experience, the planner consults the
tree-structured experiment lineage to formulate a single falsifiable hypothesis, translate
it into a minimal controlled intervention, and lock the manipulated variable,
held-constant controls, compute budget, and acceptance gates upfront. The data module
then executes the selected strategy from the reusable action space and passes the
resulting corpus through mandatory admission checks, after which the training module
trains from the frozen base checkpoint and triggers a new blackbox evaluation whose
outcomes feed the next round.

This layered structure decouples the evolution of model weights, evaluation suites, and
research workflows, while steadily accumulating a reusable skill library as a persistent
research asset alongside trained checkpoints. Model weights iterate each round against
newly exposed capability gaps, whereas observation versions evolve independently behind
the blackbox boundary in Sage Atlas (Section~\ref{sec:blackbox-dynamic-evaluation}), with
fixed anchors and explicit release tags logged every round so shifts in test difficulty
are never conflated with changes in model capability. Meanwhile, the operating workflows,
policies, and checks of the execution harness remain frozen within any single round and
are versioned only at round boundaries based on verified evidence; validated operational
strategies are likewise consolidated into the growing skill library for cross-round and
cross-campaign reuse, ensuring independent evolution with end-to-end provenance.

\subsection{Cold-Start Evolution Strategy}
\label{subsec:cold-start}

In our experiments, we observe that without cold-start evolution strategies, an
autonomous self-evolving loop tends to pursue divergent exploration paths and requires
extensive trial and error before distilling effective practices, incurring high compute
overhead. While an LLM agent can, in principle, design its own execution harness and
action space from scratch, prior post-training campaigns have already accumulated a rich
set of proven, reusable model-iteration strategies~\cite{autosft}. To leverage this
knowledge directly,
we seed the strategy library with executable evolution skills
(Figure~\ref{fig:infra-overview}) that codify established post-training practices into
standard procedures with explicit input schemas, preconditions, execution steps, and
validation checks, giving early exploration a well-structured starting action space.

Currently, \projectname{} adopts supervised fine-tuning (SFT) as its primary entry
point for capability improvement. Drawing on accumulated experience from human
post-training experts, we summarize a multi-category baseline of data-production
strategies spanning public data ingestion, targeted data synthesis, and existing data
upgrading. Each strategy family is encapsulated as a standardized executable skill with
unified interfaces and pre-training verification checks, translating diagnosed capability
gaps directly into controlled data experiments.

With cold-start initialization, the harness baseline turns this reusable action space
into an \emph{extensible seed library} across diverse post-training tasks, letting early
rounds focus on capability-driven strategy selection rather than rediscovering basic data
engineering steps. Rather than remaining a static menu, the seed library is designed to
grow over long-horizon runs: newly validated data-production strategies and operational
repairs can be packaged under the same standardized skill interface and incorporated into
the library for downstream reuse. Compared with self-evolving post-training methods that
only adjust data mixtures, filters, or dataset orderings within a fixed
pool~\cite{lamdagent, datamaster, curateevo}, an extensible skill library spanning public
data ingestion, targeted synthesis, and existing data upgrading breaks past the ceiling
of a fixed dataset and brings clearer gains across tasks.

\subsection{Expert Guidance and Experience Capture}
\label{subsec:expert-guidance}

\begin{figure}[t]
    \centering
    \includegraphics[width=\textwidth]{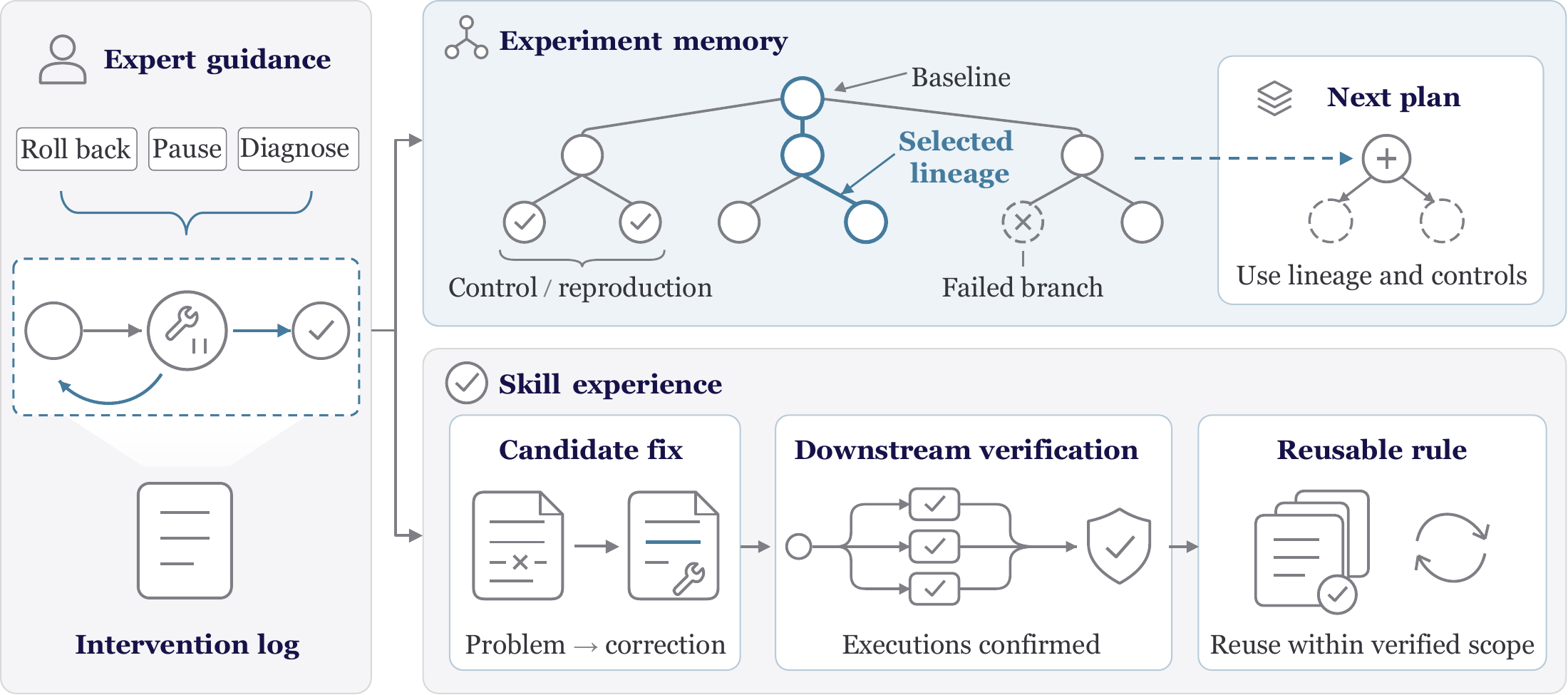}
    \caption{\textbf{Expert Guidance and Experience Capture.}
    \textbf{(Left)} On-demand human experts diagnose, pause, or roll back an active run
    and record each action in an \emph{intervention log}.
    \textbf{(Top right)} \emph{Experiment memory} tracks runs in a lineage tree rooted at
    the baseline, separating controls/reproductions, selected lineages, and failed
    branches to guide the next plan.
    \textbf{(Bottom right)} \emph{Skill experience} promotes a candidate fix to a
    reusable rule only after downstream verification confirms the repair within its
    verified scope.}
    \label{fig:expert-guidance}
\end{figure}

Even with a cold-start strategy library, long-horizon post-training remains an expensive
search in which an unguided loop can drift into unproductive branches. \projectname{}
therefore runs autonomously within preset task boundaries while allowing human experts to
intervene on demand to redirect search or repair stalled workflows
(Figure~\ref{fig:expert-guidance}). Each intervention is logged with its target context
and action; when a correction requires re-execution, the updated guidance is injected
directly into that stage's recovery context.

To keep the system from relying on repeated manual fixes, experience capture converts
one-off interventions and execution outcomes into persistent, verified
records~\cite{reflexion, curateevo, shen2026uct}. Feedback is separated into two
channels: observations tied to the current checkpoint or evaluation setup enter
\emph{experiment memory} for near-term planning, whereas generalizable workflow repairs
are stored as \emph{skill experience} for cross-round reuse. To guard against unverified
human bias, expert advice is initially recorded as tentative and promoted to a standing
rule only after downstream execution confirms its effectiveness.

Experiment memory organizes the run history as a parent--child lineage tree, recording
each node's experimental configuration, outcome, and run type (such as scientific
interventions, controls, or reproductions). Before selecting the next trial, the planner
inspects ancestor branches to avoid repeating failed paths and prioritize unverified
hypotheses. Earlier conclusions are revised through append-only updates so the evidence
trail remains intact, gradually reducing the need for manual oversight while supplying
verified lessons for harness evolution (Section~\ref{subsec:harness-improvement}).

\subsection{Self-Evolving Execution Harness}
\label{subsec:harness-improvement}

\begin{figure}[t]
    \centering
    \includegraphics[width=\textwidth]{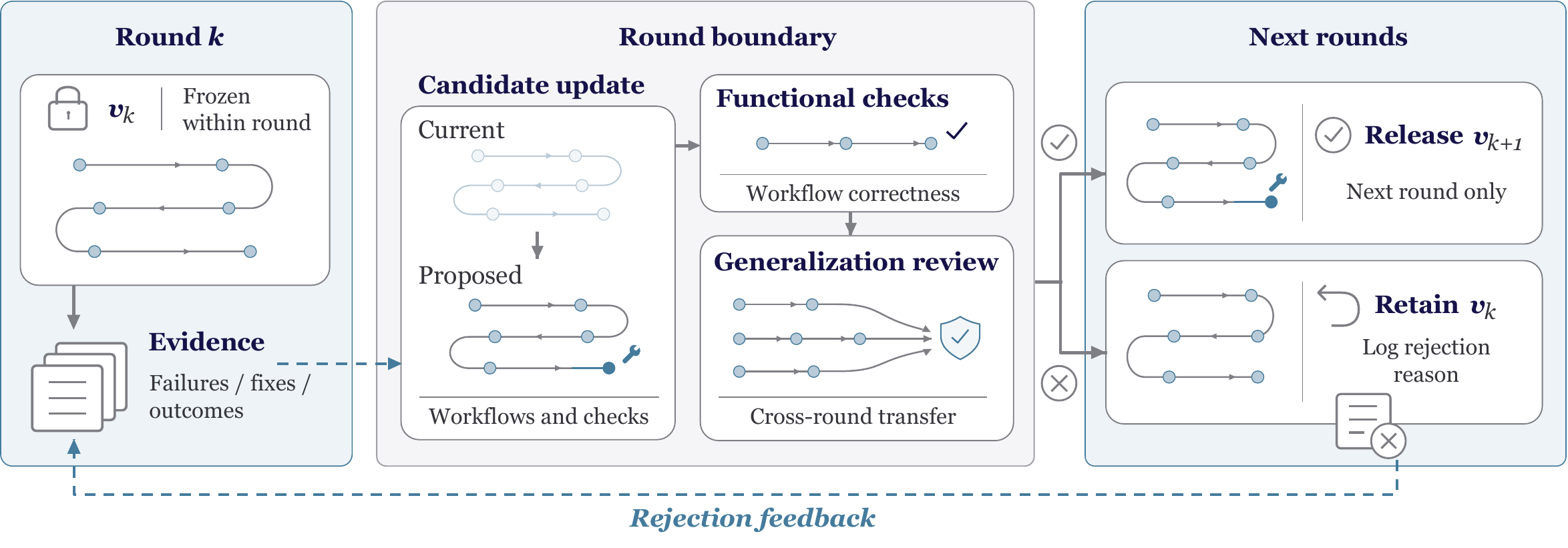}
    \caption{\textbf{Self-Evolving Execution Harness.}
    \textbf{(Left)} During round~$k$, harness version~$v_k$ remains frozen while
    execution collects evidence (failures, fixes, and outcomes).
    \textbf{(Center)} At the round boundary, evidence drives a candidate update to
    workflows and checks that must pass both \emph{functional checks} (workflow
    correctness) and \emph{generalization review} (cross-round transfer).
    \textbf{(Right)} Verified updates are released as~$v_{k+1}$ for subsequent rounds
    only, whereas failed candidates retain~$v_k$ and return their rejection reasons as
    feedback to the evidence pool.}
    \label{fig:harness-evolution}
\end{figure}

Beyond updating model weights and evaluation suites, \projectname{} evolves its
execution harness across rounds (Figure~\ref{fig:harness-evolution}). At round
boundaries, recurring execution failures and verified expert fixes are distilled into
evidence-backed candidate updates to workflows and verification rules. Every candidate
must pass functional validation and generalization review before release so that only
transferable improvements take effect in subsequent rounds, while in-flight runs stay on
their frozen version for clean attribution. Rejected candidates leave the active version
unchanged, with their rejection reasons logged for future refinement.

Self-evolving experiments consume substantial compute and engineering resources. Over
continuous iterations, \projectname{} distills actual iteration records together with
expert experience, accumulating a rich set of empirically validated post-training
strategy skills as persistent assets. Retrieved and reused across subsequent rounds and
campaigns, these verified skill assets allow the overall system to keep improving as it
runs while steadily reducing reliance on manual corrections.

\subsection{\projectname{} System Infrastructure}
\label{subsec:system-infra}

To run long-horizon self-evolution reliably on production clusters, \projectname{}
provides a modular infrastructure layer (Figure~\ref{fig:infra-overview}, bottom) that
supports pluggable execution harnesses and training engines, allowing teams to attach
the autonomous loop to existing post-training pipelines. Four engineering mechanisms
underpin its stability.

\textbf{Staged execution and recoverable state.} A deterministic state machine
orchestrates each round block by block. Every stage runs in an isolated agent session
connected via structured handoff files and must pass schema and artifact checks (with
training stages additionally registering a verified checkpoint) before unlocking
downstream work. Stage state and external job identifiers are persisted via atomic
writes under per-round locks so restarts resume unfinished stages and reattach to
healthy cluster jobs without duplicate submission, while a lightweight daemon handles
routine polling.

\textbf{Dependency-aware rollback and rerun.} When an upstream artifact proves defective
or a run drifts off course, the runtime resets that stage together with its downstream
dependency closure and invalidates stale handoff pointers, while preserving unaffected
upstream artifacts for reuse. Repair instructions enter the rerun through the recovery
context, and all rollbacks are logged separately so downstream analysis distinguishes
infrastructure retries from new scientific trials.

\textbf{Data admission gates and versioned provenance.} Every training dataset must
clear four mandatory gates covering licensing, decontamination, format integrity, and
content quality; these checks are bound directly to training submission so they cannot
be bypassed, and protected evaluation items are barred from data construction. All
datasets, checkpoints, evaluation records, Sage Atlas releases, and skill artifacts are
stored under versioned provenance for end-to-end traceability.

\textbf{Evaluation stability with Sage Atlas.} Before blackbox evaluation scores inform
planning or trigger difficulty escalation, the infrastructure verifies checkpoint
identity, observation version, coverage, and scoring protocol parity against the direct
parent run. Transient runtime faults such as job crashes or missing predictions are
isolated from genuine model regressions so they neither corrupt capability-matrix
estimates nor trigger false plateaus. Marginal score changes are gated by bounded
confirmation runs, and explicit retry and compute budgets allow unproductive branches to
terminate cleanly.

\section{Experiments}
\label{sec:experiments}

We conduct extensive experiments to evaluate Sage-Evolve-35B-A3B across 12 public benchmarks
from two complementary perspectives: long-context understanding and reasoning (the
primary target domain of our self-evolving post-training loop) and general-purpose
capabilities spanning instruction following, coding, translation, academic rebuttal, and
generative writing. In this section, we first introduce the benchmarks employed,
followed by our main evaluation results, capability-matrix analysis on Sage Atlas, and
dedicated studies on blackbox dynamic evaluation and the long-horizon \projectname{} RSI
loop.

\subsection{Benchmarks}
\label{sec:exp-benchmarks}

\subsubsection{Long-Context Benchmarks}
\label{sec:exp-benchmarks-long-context}

\textbf{LongBench v2}~\cite{longbenchv2} evaluates LLMs on realistic, challenging
long-context problems that require deep understanding and multi-step reasoning rather
than surface-level retrieval. It comprises 503 multiple-choice questions over contexts
ranging from 8K to 2M words across six major categories: single-document QA,
multi-document QA, long in-context learning, long-dialogue history understanding, code
repository understanding, and long structured data comprehension.

\textbf{RULER 128K}~\cite{ruler} extends traditional needle-in-a-haystack testing into a
comprehensive diagnostic suite for measuring the effective context size of long-context
models. Across configurable context lengths up to 128K tokens, it evaluates four task
families (retrieval, multi-hop variable tracking, aggregation, and question
answering), exposing performance degradation and positional biases as input length
scales.

\textbf{MRCR v2 256K}~\cite{mrcr} evaluates multi-round coreference resolution and
fine-grained multi-needle retrieval over long, synthetically generated multi-turn
conversations up to 256K tokens. Unlike single-needle tests with salient distractors,
MRCR v2 embeds multiple topically similar items naturally into the dialogue history and
requires the model to locate, disambiguate, and reproduce a specific requested instance,
scored via sequence-matching similarity.

\textbf{AA-LCR}~\cite{aa-lcr} evaluates long-context reasoning by assessing whether
models can extract, synthesize, and reason across realistic multi-document sets of
approximately 100K tokens. It consists of 100 challenging text-based questions spanning
roughly 230 source documents (including company reports, legal texts, academic papers,
and government consultations), requiring cross-document reasoning rather than isolated
keyword lookup.

\textbf{SummHay Joint}~\cite{summhay} evaluates long-context, query-focused summarization
and evidence attribution over large document haystacks containing repeated key insights.
Models must generate a concise summary that captures the underlying insights while
accurately citing their supporting source documents; the joint score combines automated
coverage and citation accuracy into a unified measure of grounded long-context synthesis.

\subsubsection{General Benchmarks}
\label{sec:exp-benchmarks-general}

\textbf{AdvancedIF}~\cite{advancedif} evaluates advanced instruction following under
complex single-turn instructions, multi-turn carried context, and system-prompt
steerability. It contains 1,645 human-written prompts paired with expert-authored
rubrics of up to 20 independently verifiable criteria. A response succeeds only when it
satisfies all applicable criteria, making the benchmark sensitive to subtle omissions
and conflicts across user, conversational, and system-level instructions.

\textbf{IFBench}~\cite{ifbench} measures out-of-domain generalization in verifiable
instruction following by testing models on 58 diverse, programmatically checkable
constraints beyond standard templates. Pairing real-world single-turn prompts with
multi-turn constraint tracking, it relies on deterministic Python verifiers to assess
strict adherence to formatting, counting, lexical, and structural requirements.

\textbf{LiveCodeBench v6}~\cite{livecodebench} provides a comprehensive, contamination-free
evaluation of coding capabilities by continuously collecting fresh competitive
programming problems from platforms such as LeetCode, AtCoder, and Codeforces. The v6
release expands the problem window across recent contests to evaluate algorithmic
reasoning and functional code generation against executable test suites without data
leakage.

\textbf{LiveCodeBench Pro}~\cite{livecodebench-pro} targets elite-level competitive
programming with harder algorithmic problems drawn from Codeforces, ICPC, and IOI,
accompanied by Olympiad-medalist annotations and fine-grained failure diagnostics. It
probes the upper bounds of algorithmic reasoning, edge-case handling, and implementation
reliability beyond routine coding benchmarks.

\textbf{HardMTBench}~\cite{hardmtbench} evaluates bidirectional Chinese--English machine
translation across knowledge-intensive domains such as healthcare, law, finance, and
science, where conventional translation benchmarks tend to saturate. Designed as a
difficulty-aware diagnostic suite, it evaluates terminology precision, contextual
disambiguation, and domain-faithful rendering under complex linguistic structures.

\textbf{RebuttalBench}~\cite{rebuttalbench} evaluates LLMs on academic peer-review
rebuttal generation constructed from real OpenReview discussion threads and
review--response pairs. Rather than grading surface fluency alone, it measures strategic
persuasion, perspective-taking, coverage of atomic reviewer concerns, and
evidence-grounded argumentation.

\textbf{WritingBench}~\cite{writingbench} provides a comprehensive evaluation of
long-form generative writing across 6 core domains and 100 subdomains spanning academic,
creative, persuasive, informative, and technical writing. It employs a query-dependent
evaluation protocol with instance-specific criteria to assess writing quality across
style, format, coherence, and length constraints.

\subsection{Main Results}
\label{sec:exp-main-results}

\subsubsection{Overall Benchmark Performance}
\label{sec:exp-overall-performance}

As shown in Table~\ref{tab:main-results} and Figure~\ref{fig:benchmark-overview},
Sage-Evolve-35B-A3B demonstrates leading performance across long-context benchmarks. It
achieves the best overall scores on RULER 128K (97.78), MRCR v2 (128K) (96.44), and
MRCR v2 (256K) (95.84), outperforming both 35B-scale baselines and larger flash models.
Furthermore, it delivers the best performance among models up to 35B parameters on
LongBench v2 (66.00), RULER 256K (97.21), AA-LCR (78.67), and SummHay Joint (58.32).

The model also performs strongly on general-purpose benchmarks, achieving the best
overall result on IFBench (84.20) and the best 35B-scale scores on LiveCodeBench v6
(86.86) and RebuttalBench (88.69). Across AdvancedIF (70.26), LiveCodeBench Pro
(81.16), HardMTBench (73.47), and WritingBench (76.40), Sage-Evolve-35B-A3B consistently
surpasses Qwen3.5-35B-Base and Qwen3.5-35B-A3B, demonstrating competitive performance
alongside larger models.

\begin{table*}[htbp]
  \centering
  \caption{Comprehensive performance comparison across long-context and general benchmarks. \underline{Underline} indicates the best performance among models up to 35B parameters, and \textbf{bold} indicates the best performance among all models. RebuttalBench scores are scaled to 0--100 for consistency.}
  \label{tab:main-results}
  \renewcommand{\arraystretch}{1.40}
  \setlength{\tabcolsep}{5pt}
  \begin{adjustbox}{max width=\textwidth}
  \begin{tabular}{ll>{\columncolor{taiyiblue!14}}ccccccc}
    \toprule
    \textbf{Benchmark} &
    \textbf{Description} &
    \makecell[c]{\textbf{Sage-Evolve-}\\\textbf{35B-A3B}} &
    \makecell[c]{\textbf{Qwen3.5-}\\\textbf{35B-Base}} &
    \makecell[c]{\textbf{Qwen3.5-}\\\textbf{35B-A3B}} &
    \makecell[c]{\textbf{Qwen3.6-}\\\textbf{35B-A3B}} &
    \makecell[c]{\textbf{Qwen3.8-}\\\textbf{27B}} &
    \makecell[c]{\textbf{GLM-5.3-}\\\textbf{Flash}} &
    \makecell[c]{\textbf{DeepSeek-}\\\textbf{V4.1-Flash}} \\
    \midrule
    \rowcolor{gray!15}
    \multicolumn{9}{l}{\textbf{Long-Context Tasks}} \\
    LongBench v2      & Long-Context Multitask Reasoning & \underline{66.00}          & 52.09 & 58.05 & 55.07 & 63.82 & 61.03          & \textbf{68.59} \\
    RULER 128K        & Effective Context Evaluation     & \textbf{\underline{97.78}} & 87.70 & 97.50 & 97.30 & 97.50 & 89.10          & 93.83          \\
    RULER 256K        & Extended Context Evaluation      & \underline{97.21}          & 79.10 & 95.80 & 96.60 & 96.60 & 95.82          & \textbf{97.84} \\
    MRCR v2 (128K)    & Multi-Round Coreference          & \textbf{\underline{96.44}} & 28.89 & 73.31 & 91.53 & 91.53 & 83.81          & 92.48          \\
    MRCR v2 (256K)    & Extended Multi-Round Coreference & \textbf{\underline{95.84}} & 12.92 & 39.32 & 65.87 & 85.71 & 59.46          & 69.76          \\
    AA-LCR            & Multi-Document Reasoning         & \underline{78.67}          & 44.00 & 67.00 & 66.00 & 77.33 & 71.67          & \textbf{79.67} \\
    SummHay Joint     & Grounded Summarization           & \underline{58.32}          & 10.29 & 26.07 & 27.41 & 42.16 & \textbf{61.30} & 48.10          \\
    \rowcolor{gray!15}
    \multicolumn{9}{l}{\textbf{Instruction Following Tasks}} \\
    AdvancedIF        & Rubric-Based Instruction Following & 70.26                    & 58.94 & 67.47 & \underline{73.21} & 69.80 & \textbf{73.27} & 71.78          \\
    IFBench           & Out-of-Domain Verifiable IF      & \textbf{\underline{84.20}} & 46.06 & 66.66 & 59.20 & 76.39 & 76.63          & 63.28          \\
    \rowcolor{gray!15}
    \multicolumn{9}{l}{\textbf{Coding Tasks}} \\
    LiveCodeBench v6  & Competitive Programming          & \underline{86.86}          & 69.14 & 70.29 & 71.43 & 86.29 & \textbf{88.00} & \textbf{88.00} \\
    LiveCodeBench Pro & Olympiad-Level Coding            & 81.16                      & 50.14 & 49.15 & 60.91 & \underline{85.27} & 79.04          & \textbf{86.97} \\
    \rowcolor{gray!15}
    \multicolumn{9}{l}{\textbf{Translation, Writing \& Review Tasks}} \\
    HardMTBench       & Knowledge-Intensive ZH--EN MT    & 73.47                      & 68.81 & 73.27 & \underline{74.00} & 72.85 & \textbf{74.22} & 73.24          \\
    WritingBench      & Long-Form Generative Writing     & 76.40                      & 73.22 & 74.55 & 77.01 & \underline{78.93} & \textbf{79.90} & 77.49          \\
    RebuttalBench     & Academic Peer-Review Rebuttal    & \underline{88.69}          & 83.19 & 83.31 & 88.14 & 87.14 & \textbf{90.60} & 89.60          \\
    \bottomrule
  \end{tabular}
  \end{adjustbox}
\end{table*}

\subsubsection{Sage Atlas Performance}
\label{sec:exp-sage-atlas-performance}

Table~\ref{tab:sage-atlas-results} reports model performance on Sage Atlas across
long-context reading comprehension, instruction following, and coding. Sage-Evolve-35B-A3B
achieves a three-domain macro average of 69.94 (64.90 on long-context, 71.93 on
instruction following, and 73.00 on coding), representing a +33.91 gain over the base
model Qwen3.5-35B-Base (36.03). It attains the best 35B-scale score on
instruction following (71.93, surpassing Qwen3.8-27B by +0.94), and outperforms the
same-architecture Qwen3.5-35B-A3B (58.14, +11.80) and Qwen3.6-35B-A3B (57.90, +12.04)
by roughly 12 points in macro average. Furthermore, it surpasses the larger
GLM-5.3-Flash overall (69.94 vs.\ 68.23, +1.71), with clear margins in both
long-context (+4.05) and instruction following (+6.43). These results confirm that the
capability gains generalize to dynamically refreshed evaluation suites rather than
overfitting static public benchmarks.

\begin{table*}[htbp]
  \centering
  \caption{Performance comparison on Sage Atlas across long-context reading comprehension, instruction following, and coding. \underline{Underline} indicates the best performance among models up to 35B parameters, and \textbf{bold} indicates the best performance among all models.}
  \label{tab:sage-atlas-results}
  \renewcommand{\arraystretch}{1.15}
  \setlength{\tabcolsep}{6pt}
  \begin{adjustbox}{max width=\textwidth}
  \begin{tabular}{l>{\columncolor{taiyiblue!14}}ccccccc}
    \toprule
    \textbf{Domain} &
    \makecell[c]{\textbf{Sage-Evolve-}\\\textbf{35B-A3B}} &
    \makecell[c]{\textbf{Qwen3.5-}\\\textbf{35B-Base}} &
    \makecell[c]{\textbf{Qwen3.5-}\\\textbf{35B-A3B}} &
    \makecell[c]{\textbf{Qwen3.6-}\\\textbf{35B-A3B}} &
    \makecell[c]{\textbf{Qwen3.8-}\\\textbf{27B}} &
    \makecell[c]{\textbf{GLM-5.3-}\\\textbf{Flash}} &
    \makecell[c]{\textbf{DeepSeek-}\\\textbf{V4.1-Flash}} \\
    \midrule
    Long-Context          & 64.90             & 38.20 & 46.45 & 47.97 & \textbf{\underline{67.37}} & 60.85 & 65.54          \\
    Instruction Following & \underline{71.93} & 32.21 & 64.96 & 59.06 & 70.99                      & 65.50 & \textbf{79.06} \\
    Coding                & 73.00             & 37.67 & 63.00 & 66.67 & \underline{75.33}          & 78.33 & \textbf{89.00} \\
    \midrule
    \textbf{Macro Average} & 69.94            & 36.03 & 58.14 & 57.90 & \underline{71.23}          & 68.23 & \textbf{77.87} \\
    \bottomrule
  \end{tabular}
  \end{adjustbox}
\end{table*}

\subsubsection{Post-Training Evolution Performance}
\label{sec:exp-posttrain-evolve}

\begin{figure*}[htbp]
    \centering
    \includegraphics[width=\textwidth]{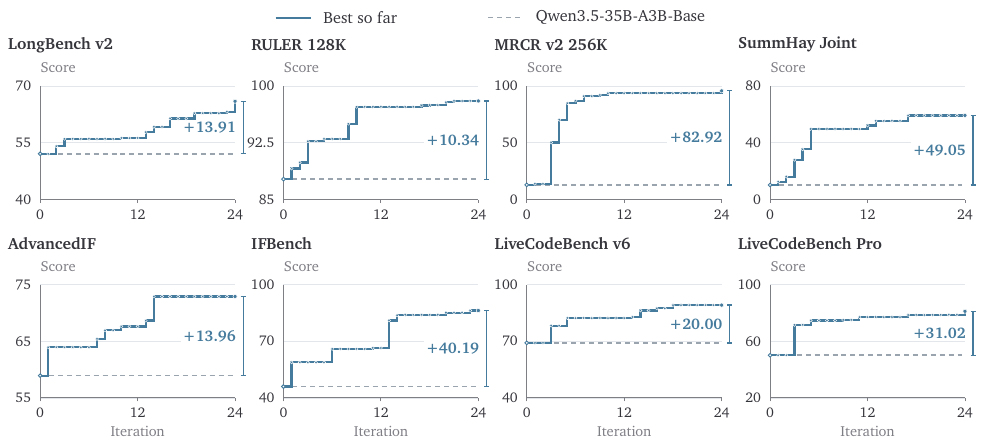}
    \caption{
      % \textcolor{red}{\textbf{[To be refined.]}}
      \textbf{Iterative post-training evolution across eight benchmarks.}
    Cumulative best-so-far curves (solid blue) over 24 autonomous iterations starting
    from Qwen3.5-35B-A3B-Base (dashed gray) across long-context (LongBench v2, RULER
    128K, MRCR v2 256K, SummHay Joint), instruction-following (AdvancedIF, IFBench),
    and coding (LiveCodeBench v6, LiveCodeBench Pro) benchmarks. Bracketed values
    denote total gains relative to the base model.}
    \label{fig:posttrain-evolution}
\end{figure*}

Figure~\ref{fig:posttrain-evolution} tracks the cumulative best-so-far trajectories over
24 autonomous post-training iterations starting from Qwen3.5-35B-A3B-Base across eight
benchmarks. Long-context benchmarks exhibit clear multi-stage progress: MRCR v2 256K
(+82.92) and SummHay Joint (+49.05) surge during the early rounds (iterations 3--6) and
continue climbing thereafter, while RULER 128K (+10.34) crosses 97 by mid-campaign and
consolidates steadily. On the more reasoning-intensive LongBench v2 (+13.91), progress
briefly plateaus around 56 over the first 12 iterations before stepping up repeatedly
between iterations 13 and 24 to reach 66.00.

Instruction-following and coding benchmarks follow a similar pattern of sustained
stepwise improvement. After an initial plateau, both IFBench (+40.19) and AdvancedIF
(+13.96) experience a pronounced second jump around iterations 13--14, with IFBench
rising from roughly 66 to over 81 and peaking at 86.25. LiveCodeBench v6 (+20.00) and
LiveCodeBench Pro (+31.02) likewise maintain steady gains through the later rounds after
clearing their early jump. Across all eight benchmarks, the ability to break out of
intermediate plateaus confirms that dynamic observation keeps surfacing actionable gaps
and converting long-horizon iterations into cumulative cross-task gains.

\subsection{Influence of Dynamic Observation in the RSI Loop}
\label{sec:exp-study-blackbox}
\label{sec:exp-dynamic-vs-static}

\begin{figure}[htbp]
    \centering
    \includegraphics[width=0.99\textwidth]{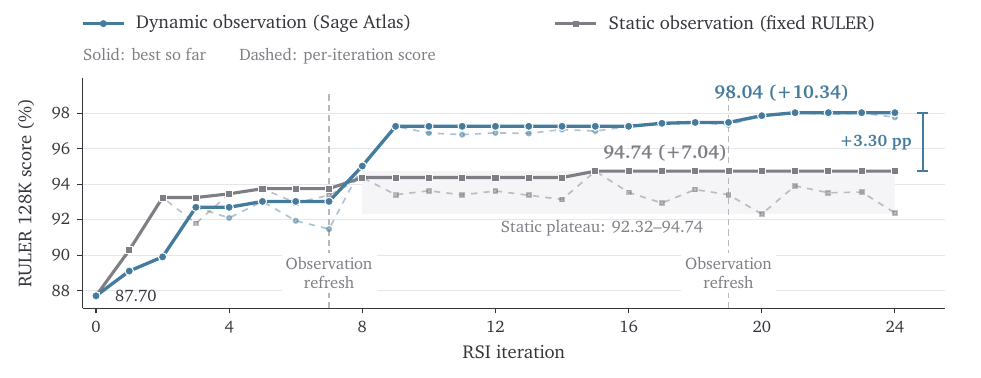}
    \caption{
      % \textcolor{red}{\textbf{[To be refined.]}}
    \textbf{Dynamic vs.\ static observation across 24 RSI iterations on RULER
    128K.} Starting from the same initial point (87.70 at iteration 0), dynamic
    observation via Sage Atlas breaks out following observation refreshes at iterations
    7 and 19 to reach 98.04 (+10.34), whereas static evaluation on fixed RULER peaks at
    94.74 (+7.04) at iteration 15 and oscillates between 92.32 and 93.91 through
    iteration 24.}
    \label{fig:dynamic-vs-static-rsi}
\end{figure}

To isolate the role of blackbox dynamic observation in the RSI loop, we compare the
Sage Atlas--guided trajectory across 24 iterations against a static-observation campaign
initialized from the same starting point (iteration 0, 87.70) and steered directly by
fixed RULER evaluation (Figure~\ref{fig:dynamic-vs-static-rsi}). Both settings achieve
rapid early gains over the first five iterations (reaching 93.03 and 93.75,
respectively). Beyond iteration 8, however, the static loop enters an extended
stagnation and oscillation regime, fluctuating between 92.32 and 94.74 through
iteration 24; after peaking at 94.74 (+7.04) at iteration 15, it remains trapped between
92.32 and 93.91 over the final nine rounds without ever crossing 95. By contrast,
dynamic observation breaks out of intermediate plateaus following observation refreshes
at iterations 7 and 19, surging first to 97.27 by iteration 9 and climbing further to
98.04 (+10.34 over baseline, +3.30 points ahead of the static peak) by iteration 21.
This 24-iteration comparison shows that static evaluation saturates early in
long-horizon RSI~\cite{reuse, lim2026}, whereas blackbox dynamic observation sustains
genuine capability progress.

\subsection{Evaluation Quality of Sage Atlas}
\label{sec:app-sage-atlas-evolution}

To validate whether Sage Atlas, the blackbox dynamic evaluation component of
\projectname{}, sustains evaluation quality over long-horizon autonomous post-training, we
examine six consecutive read-only releases \texttt{V1}--\texttt{V6} in long-context
reading comprehension. At initialization~\texttt{V1}, mapping existing public benchmarks
onto the structured capability matrix leaves broad blind spots, covering only $45.1\%$ of
capability cells with pronounced cross-cell skew. Starting from this baseline, each
subsequent cycle executes diagnostic planning, targeted gap filling from curated offline
documents, verified difficulty escalation protected by the three-layer defense,
and two-tier experience consolidation. Our empirical study directly tests three core
claims of this dynamic evaluation pipeline: first, whether diagnostic planning and
targeted gap filling eliminate coverage blind spots and balance sampling across the
capability matrix; second, whether iterative difficulty escalation under the three-layer
defense eliminates ceiling saturation without introducing rank-inversion noise across
capability tiers; and third, whether the iterative pipeline combining admission gating
and experience consolidation steadily widens inter-model separation while preserving
frontier headroom.

Because dynamic item banks shift in overall difficulty across iterations, longitudinal
evaluation must separate intrinsic benchmark evolution from changes in model rosters
or grading standards. We therefore evaluate every read-only release $\mathcal{D}$ on a
fixed multi-family reference model cohort $\mathcal{M}$ under a frozen inference
configuration and a version-locked judge rubric across all six releases. Formally, let
$\mathcal{C}$ denote the structured capability matrix partitioning the domain, let
$n_c \ge 0$ denote the item count in cell $c \in \mathcal{C}$, and let
$\mathcal{M}_{\mathrm{top}} \subset \mathcal{M}$ denote the leading frontier subset
within the reference cohort. For each item $x \in \mathcal{D}$ and model
$m \in \mathcal{M}$, let $s_m(x) \in [0, 1]$ be the item-level normalized score and let
$\bar{s}_m = \frac{1}{|\mathcal{D}|} \sum_{x \in \mathcal{D}} s_m(x)$ be the mean
normalized score of model $m$. Throughout this section, $\uparrow$ denotes higher-is-better and
$\downarrow$ denotes lower-is-better.

\subsubsection{Evaluation Protocol and Metrics}
\label{subsec:app-rc-metrics}

\textbf{Taxonomy Coverage ($\mathrm{Coverage}\,\mathord{\uparrow}$).}
Holistic benchmark design requires systematic coverage across well-defined capability
strata rather than concentrating evaluation on a narrow subset of
scenarios~\cite{liang2023holistic,burnell2023rethink}. We measure structural
completeness via the fraction of capability cells populated by at least one item:
\begin{equation}
\label{eq:app-coverage}
\mathrm{Coverage}(\mathcal{D}) = \frac{\bigl|\{c \in \mathcal{C} : n_c > 0\}\bigr|}{|\mathcal{C}|}.
\end{equation}
Higher coverage indicates fewer blind spots across the intended capability space.

\textbf{Cell Balance Coefficient of Variation ($\mathrm{CV}\,\mathord{\downarrow}$).}
Coverage alone does not prevent item mass from collapsing into a few easily synthesized
cells. Following standard ratio-scale dispersion analysis~\cite{abdi2010cv} and balanced
multi-scenario evaluation principles~\cite{liang2023holistic}, we quantify distributional
uniformity across capability cells via the coefficient of variation:
\begin{equation}
\label{eq:app-cv}
\begin{gathered}
\mathrm{CV}(\mathcal{D}) = \frac{\sqrt{\frac{1}{|\mathcal{C}|}\sum_{c \in \mathcal{C}} (n_c - \bar{n})^2}}{\bar{n}}, \\
\bar{n} = \frac{1}{|\mathcal{C}|}\sum_{c \in \mathcal{C}} n_c.
\end{gathered}
\end{equation}
A lower $\mathrm{CV}$ indicates a more uniform allocation of items across cells,
preventing aggregate scores from being dominated by over-represented strata.

\textbf{Ceiling Saturation and Rank-Inversion Rates ($\mathrm{SatRate}\,\mathord{\downarrow}$, $\mathrm{InvRate}\,\mathord{\downarrow}$).}
Benchmarks lose diagnostic utility as frontier models reach ceiling
performance~\cite{ott2022mapping,kiela2021dynabench}, whereas noisy or ambiguous prompts
can induce spurious failures in stronger models relative to weaker peers of the same
lineage~\cite{rodriguez2021evaluation,reuel2024betterbench,qian2026benchmark2}. Given a calibrated
stronger--weaker intra-family model pair $(m_{\mathrm{strong}}, m_{\mathrm{weak}})$ from
the reference cohort, we track item validity via the all-pass saturation rate and the
rank-inversion rate:
\begin{gather}
\label{eq:app-sat-inv}
\mathrm{SatRate}(\mathcal{D}) = \frac{1}{|\mathcal{D}|}\sum_{x \in \mathcal{D}} \mathbb{I}\!\left[\min_{m \in \mathcal{M}} s_m(x) \ge 0.999\right], \\
\mathrm{InvRate}(\mathcal{D}) = \frac{1}{|\mathcal{D}|}\sum_{x \in \mathcal{D}} \mathbb{I}\!\left[s_{m_{\mathrm{weak}}}(x) - s_{m_{\mathrm{strong}}}(x) > 0.10\right].
\end{gather}
Lower $\mathrm{SatRate}$ confirms the elimination of trivial ceiling items, while lower
$\mathrm{InvRate}$ directly operationalizes our rank-consistency gate and captures an
ordering-validity dimension distinct from the aggregate discriminability metrics evaluated
below~\cite{reuel2024betterbench,qian2026benchmark2}.

\textbf{Inter-Model Spread ($\mathrm{Spread}\,\mathord{\uparrow}$).}
To quantify overall dynamic range across capability tiers~\cite{li2025crowdsourced}, we
compute the accuracy gap between the strongest and weakest models in the reference
cohort:
\begin{equation}
\label{eq:app-spread}
\mathrm{Spread}(\mathcal{D}) = \max_{m \in \mathcal{M}} \bar{s}_m - \min_{m \in \mathcal{M}} \bar{s}_m.
\end{equation}
A wider spread means the benchmark stretches models across a broader performance
spectrum rather than compressing distinct capability tiers together.

\textbf{Pairwise Gini's Mean Difference ($\mathrm{GMD}\,\mathord{\uparrow}$).}
Because score ranges may be skewed or dominated by extreme outliers, sample variance can
distort inter-model separation~\cite{yitzhaki2003gini}. To measure average pairwise
separability robustly across any model subset
$\mathcal{S} \subseteq \mathcal{M}$~\cite{yitzhaki2003gini,li2025crowdsourced}, we
adopt Gini's Mean Difference:
\begin{equation}
\label{eq:app-gmd}
\mathrm{GMD}(\mathcal{S}) = \frac{2}{|\mathcal{S}|(|\mathcal{S}| - 1)} \sum_{\substack{m_i, m_j \in \mathcal{S} \\ i < j}} \bigl|\bar{s}_{m_i} - \bar{s}_{m_j}\bigr|.
\end{equation}
Higher $\mathrm{GMD}$ implies larger expected performance margins between any two
randomly chosen models in $\mathcal{S}$.

\textbf{Composite Benchmark Discriminability ($\mathrm{B}^2\,\mathord{\uparrow}$).}
Inspired by systematic benchmark meta-evaluation frameworks such as
Benchmark$^2$~\cite{qian2026benchmark2} and prior principles emphasizing multi-axis
validity, ceiling headroom, and frontier
separability~\cite{li2025crowdsourced,reuel2024betterbench,rodriguez2021evaluation,ott2022mapping},
we construct a bounded composite discriminability score $\mathrm{B}^2 \in [0, 100]$ that
aggregates cohort-wide separability, frontier-subset separability, frontier ceiling
headroom, and item-level informativeness. Let $\mathcal{D}_{+} = \{x \in \mathcal{D} : \bar{s}(x) > 0\}$
denote items with non-zero cohort mean accuracy $\bar{s}(x)$, and let $\mathrm{GMD}_x$
denote the pairwise Gini's mean difference over $\{s_m(x)\}_{m \in \mathcal{M}}$:
\begin{gather}
\label{eq:app-b2-components}
\mathrm{Sep}_{\mathrm{all}} = \min\!\left(1,\, \frac{\mathrm{GMD}(\mathcal{M})}{0.12}\right), \qquad
\mathrm{Sep}_{\mathrm{top}} = \min\!\left(1,\, \frac{\mathrm{GMD}(\mathcal{M}_{\mathrm{top}})}{0.12}\right), \\
\mathrm{Headroom} = \min\!\left(1,\, \max\!\left(0,\, \frac{1 - \bar{s}_{\mathrm{top}}}{0.30}\right)\right), \\
\mathrm{ItemDiscrimRate} = \frac{1}{|\mathcal{D}_{+}|}\sum_{x \in \mathcal{D}_{+}} \mathbb{I}\!\left[\mathrm{GMD}_x \ge 0.08 \;\lor\; \Bigl(\max_{m \in \mathcal{M}} s_m(x) - \min_{m \in \mathcal{M}} s_m(x)\Bigr) \ge 0.15\right], \label{eq:app-item-discrim}
\end{gather}
where $\bar{s}_{\mathrm{top}} = \frac{1}{|\mathcal{M}_{\mathrm{top}}|} \sum_{m \in
\mathcal{M}_{\mathrm{top}}} \bar{s}_m$. Scaled to a $0$--$100$ range for consistency
with benchmark scores, the composite $\mathrm{B}^2$ index is defined as:
\begin{equation}
\label{eq:app-b2-score}
\mathrm{B}^2(\mathcal{D}) = 100 \times \bigl(0.35\,\mathrm{Sep}_{\mathrm{all}} + 0.30\,\mathrm{Sep}_{\mathrm{top}} + 0.20\,\mathrm{Headroom} + 0.15\,\mathrm{ItemDiscrimRate}\bigr).
\end{equation}
Each component targets a distinct failure mode. Both $\mathrm{Sep}_{\mathrm{all}}$ and
$\mathrm{Sep}_{\mathrm{top}}$ reward clear model ordering across the full cohort and the
leading frontier tier~\cite{li2025crowdsourced,yitzhaki2003gini}, while
$\mathrm{Headroom}$ penalizes premature saturation among top models~\cite{ott2022mapping}
and $\mathrm{ItemDiscrimRate}$ measures the share of active items that meaningfully
differentiate between models~\cite{rodriguez2021evaluation}.

\subsubsection{Longitudinal Evolution Results}
\label{subsec:app-rc-results}

\begin{figure*}[htbp]
  \centering
  \includegraphics[width=\textwidth]{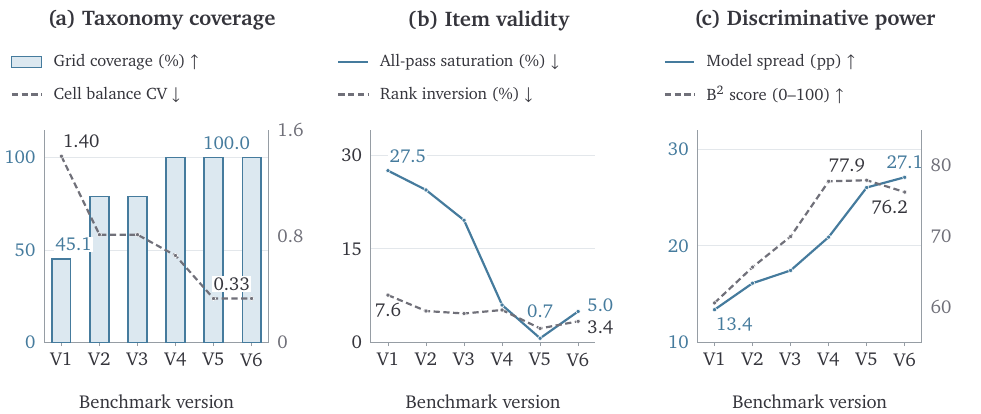}
  \caption{\textbf{Longitudinal evaluation of Sage Atlas across read-only releases \texttt{V1}--\texttt{V6} in long-context reading comprehension.}
  \textbf{(a) Taxonomy Coverage:} Tracks capability-matrix coverage and cross-cell distributional balance across releases.
  \textbf{(b) Item Validity:} Tracks all-pass ceiling saturation and intra-family rank-inversion rates under the three-layer quality defense.
  \textbf{(c) Discriminative Power:} Tracks inter-model spread and composite $\mathrm{B}^2$ discriminability on a fixed multi-family reference cohort.}
  \label{fig:app-sage-atlas-rc-evolution}
\end{figure*}

Across six consecutive read-only releases \texttt{V1}--\texttt{V6} in long-context
reading comprehension, Sage Atlas simultaneously closes structural blind spots across the
capability matrix, removes ceiling items while reducing rank inversions under the
three-layer defense, and doubles inter-model separability, as shown in
Figure~\ref{fig:app-sage-atlas-rc-evolution}. First, matrix coverage rises monotonically
from $45.1\%$ at \texttt{V1} to $79.2\%$ at \texttt{V2}--\texttt{V3} and reaches full
$100.0\%$ coverage from \texttt{V4} onward, while cross-cell balance $\mathrm{CV}$
decreases from $1.40$ to $0.33$, a $76.3\%$ reduction in distributional imbalance.
Second, item validity improves substantially without trading saturation for spurious
difficulty. The all-pass saturation rate drops sharply from $27.5\%$ at \texttt{V1} to $0.7\%$
at \texttt{V5} and remains low at $5.0\%$ in \texttt{V6}, while the rank-inversion rate
falls from $7.6\%$ at \texttt{V1} to $2.3\%$ at \texttt{V5} and $3.4\%$ in \texttt{V6},
cutting anomalous ordering inversions by more than half. Third, benchmark
discriminability strengthens across iterations. Under the fixed multi-family
reference model cohort, inter-model spread doubles monotonically from $13.4\text{ pp}$ at
\texttt{V1} to $27.1\text{ pp}$ at \texttt{V6}, and composite $\mathrm{B}^2$ rises from
$60.6$ to a peak of $77.9$ at \texttt{V5} before holding at $76.2$ in \texttt{V6},
supported by an increase in item-level discriminability from $57.3\%$ to $86.1\%$ at
\texttt{V6}. Meanwhile, the mean accuracy of the frontier subset $\bar{s}_{\mathrm{top}}$
remains at $65.7\%$ in \texttt{V6} while the
all-zero item rate drops from $12.3\%$ at \texttt{V1} to $2.5\%$ at \texttt{V6}, showing
that substantial frontier headroom is preserved without drifting into unsolvable items.
Taken together, the \texttt{V1}--\texttt{V6} trajectory demonstrates that
Sage Atlas overcomes the usual trade-off among breadth, difficulty, and reliability in
evolving benchmarks. Rather than sacrificing item validity to fill blind spots or trading
saturation for ambiguous, noisy failures, the closed-loop combination of matrix-guided
planning, three-layer verification, and admission gating converts saturated benchmark mass
into genuine discriminative signal while substantially lowering ordering noise. Moreover,
sustaining high separability and low rank inversion through \texttt{V6} confirms that
iterative difficulty escalation remains well-calibrated without over-hardening, providing
a durable, high-signal observation space for long-horizon post-training.

\subsubsection{Near-Saturated Cell Escalation}
\label{subsec:app-singlecell-escalation}

\begin{figure}[b]
  \centering
  \includegraphics[width=0.92\textwidth]{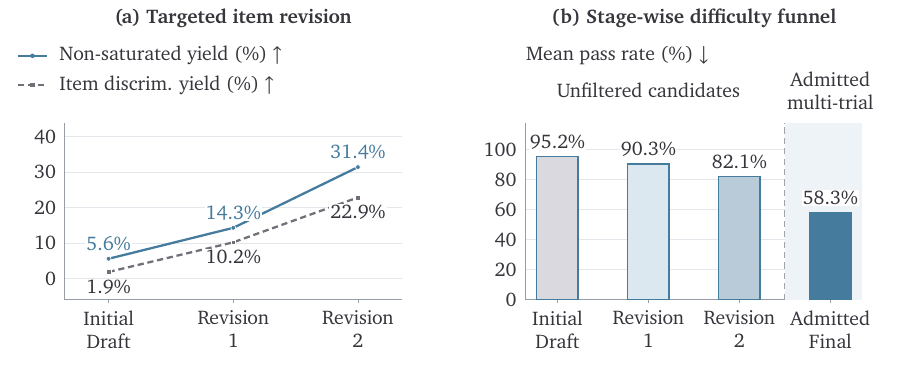}
  \caption{\textbf{Controlled difficulty escalation on a near-saturated capability cell.}
  \textbf{(a) Targeted Item Revision:} Tracks non-saturated yield and item-level discriminative yield across unfiltered draft and revision stages.
  \textbf{(b) Stage-Wise Difficulty Funnel:} Compares cohort mean pass rates across unfiltered revision stages against multi-trial re-evaluation of the admitted final set.}
  \label{fig:app-sage-atlas-singlecell}
\end{figure}

While full-matrix evolution tracks macro-level progress across an entire domain,
plateaued post-training campaigns frequently encounter near-saturated capability cells
where initial drafts exceed a $95\%$ pass rate. To evaluate the difficulty-escalation
mechanism introduced in Section~\ref{subsec:difficulty-escalation} in isolation, we
conduct a controlled experiment inside a near-saturated long-context reading comprehension
cell, tracing candidate drafts from targeted item revision through the three-layer
defense and admission gating on the same source passages. Here \texttt{Initial Draft}
denotes the initial question draft, while \texttt{Revision 1} and \texttt{Revision 2}
denote the first and second targeted revisions produced after inspecting probe models'
reasoning traces to close shortcuts; together they form the unfiltered candidate pool
prior to gating. Items that clear the three-layer defense and admission gates constitute
\texttt{Admitted Final}, which undergoes multi-trial re-evaluation on the probe cohort and
is separately checked on an isolated independent blind-test cohort.

To keep evaluation criteria consistent across granularities, our single-cell metrics
directly extend the definitions in Section~\ref{subsec:app-rc-metrics}. In the left
panel of Figure~\ref{fig:app-sage-atlas-singlecell}, non-saturated yield equals
$1 - \mathrm{SatRate}$, the complement of all-pass saturation $\mathrm{SatRate}$ in
Equation~\ref{eq:app-sat-inv}, measuring the share of unfiltered drafts where at least
one probe model falls short of full credit. Item discriminative yield applies the item-level separation criterion of
$\mathrm{ItemDiscrimRate}$ from Equation~\ref{eq:app-item-discrim}, normalized by the
full unfiltered draft count $|\mathcal{D}|$ at each revision stage, measuring the
fraction of drafts that separate passing from failing probe models. In the right panel of
Figure~\ref{fig:app-sage-atlas-singlecell}, mean pass rate measures the cohort-level
mean accuracy $\bar{s}$ across all model--item trials.

Without post-hoc item selection, targeted item revision steadily raises usable yield
across the unfiltered draft pool, as shown in the left panel of
Figure~\ref{fig:app-sage-atlas-singlecell}. From \texttt{Initial Draft} through
\texttt{Revision 1} to \texttt{Revision 2}, non-saturated yield $1 - \mathrm{SatRate}$
rises $5.6\times$ from $5.6\%$ to $14.3\%$ and $31.4\%$, while item discriminative yield
grows over $12\times$ from $1.9\%$ to $10.2\%$ and $22.9\%$. The right panel of
Figure~\ref{fig:app-sage-atlas-singlecell} reports mean pass rates along the four-stage
difficulty funnel. Across the unfiltered candidate pool, targeted revision lowers mean
pass rate from $95.2\%$ at \texttt{Initial Draft} to $90.3\%$ at \texttt{Revision 1} and
$82.1\%$ at \texttt{Revision 2}. Applying the three-layer defense and admission gates
yields \texttt{Admitted Final}, bringing the multi-trial mean pass rate on probe models
down to $58.3\%$, a $36.9\text{ pp}$ drop relative to \texttt{Initial Draft}. In addition,
evaluating \texttt{Admitted Final} on the isolated independent blind-test cohort yields a
$37.5\%$ mean pass rate, with $75.0\%$ of admitted items remaining non-saturated,
confirming that the escalated difficulty generalizes beyond the probe cohort rather than
overfitting to probe-specific failures.
\subsection{Stability for Long-Horizon RSI Tasks}
\label{sec:exp-long-horizon-stability}

\begin{table*}[th]
  \centering
  \caption{Long-horizon runtime stability telemetry across two production \projectname{} RSI campaigns (RSI Task-A and RSI Task-B). Active execution time excludes cluster queue waits and maintenance pauses; two stages in RSI Task-B remain in flight (\texttt{waiting}/\texttt{pending}), and completion rate is computed over all finalized stages.}
  \label{tab:rsi-stability}
  \renewcommand{\arraystretch}{1.15}
  \setlength{\tabcolsep}{8pt}
  \begin{adjustbox}{max width=\textwidth}
  \begin{tabular}{l>{\columncolor{taiyiblue!14}}ccc}
    \toprule
    \textbf{Stability Metric} &
    \textbf{Combined} &
    \textbf{RSI Task-A} &
    \textbf{RSI Task-B} \\
    \midrule
    \rowcolor{gray!15}
    \multicolumn{4}{l}{\textbf{Runtime Horizon \& Stage Execution}} \\
    Effective Campaign Span (Days)                & 26.1              & 10.1              & 16.0              \\
    Active Execution Time, excl.\ Queue (Hours)   & 338.2             & 212.0             & 126.2             \\
    Finalized Stages Completed                    & 251 / 251 (100\%) & 150 / 150 (100\%) & 101 / 101 (100\%) \\
    Total Stage Dispatches / Checkpointed Resumes & 637               & 231               & 406               \\
    Stages Resumed Across Async Waits             & 36                & 18                & 18                \\
    \rowcolor{gray!15}
    \multicolumn{4}{l}{\textbf{Fault Recovery, Gates \& Autonomy}} \\
    Failure Retries / Affected Stages             & 45 / 15           & 11 / 8            & 34 / 7            \\
    Automatic Fault Self-Recovery Rate            & 15 / 15 (100\%)   & 8 / 8 (100\%)     & 7 / 7 (100\%)     \\
    Data Admission Gate Pass Rate                 & 23 / 23 (100\%)   & 13 / 13 (100\%)   & 10 / 10 (100\%)   \\
    On-Demand Expert Interventions (Rollbacks)    & 11 (6)            & 10 (5)            & 1 (1)             \\
    \bottomrule
  \end{tabular}
  \end{adjustbox}
\end{table*}

Table~\ref{tab:rsi-stability} summarizes runtime state-machine telemetry and
fault-recovery logs from two production campaigns, RSI Task-A and RSI Task-B. Running
over effective spans of 10.1 and 16.0 days, the two campaigns log 338.2 active execution
hours excluding cluster queue waits and maintenance pauses, split between 212.0 hours
for Task-A and 126.2 hours for Task-B. Across all 251 finalized stages, the
deterministic state machine reaches a 100\% completion rate over 637 stage dispatches
and checkpointed resumes. Thirty-six stages recovered cleanly across asynchronous waits,
including a single stage that spanned 112 poll-and-resume cycles without duplicate job
submission. On the fault-handling side, 45 retries occurred across 15 affected stages,
and all 15 recovered automatically within bounded retry budgets without cascading
failures or stale downstream artifacts. Every one of the 23 data-validation stages
passed the mandatory admission gate~\cite{posttrainbench}. Over both multi-week runs,
human experts stepped in only 11 times on demand, including 6 dependency-aware rollbacks
that reset downstream work while reusing unaffected upstream outputs, with RSI Task-B
requiring just a single intervention. These logs show that stateful recovery and bounded
self-healing sustain reliable long-horizon execution in production.

\section{Case Studies}
\label{sec:case-study}

We present two long-context case studies (mathematical textbook navigation and
cross-document evidence synthesis) to illustrate how \projectname{} closes the loop
from diagnosed capability gaps to verified post-training improvements using
decontaminated, independent training examples.

\begin{figure}[thbp]
    \centering
    \begin{subfigure}[t]{0.47\textwidth}
        \centering
        \includegraphics[width=\linewidth]{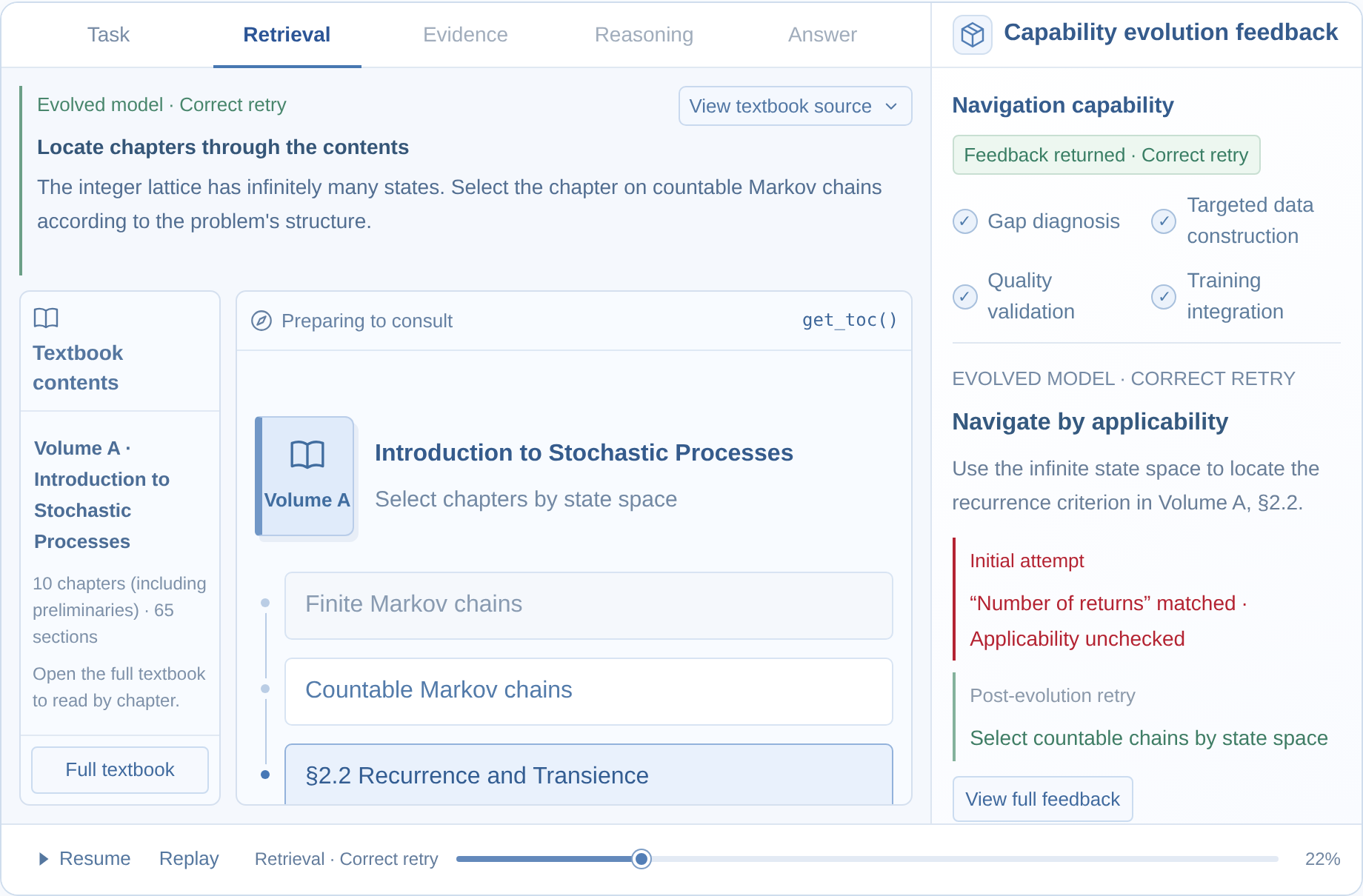}
        \caption{Retrieval: scope-aware routing.}
        \label{fig:case1-stage1}
    \end{subfigure}
    \hspace{8pt}
    \begin{subfigure}[t]{0.47\textwidth}
        \centering
        \includegraphics[width=\linewidth]{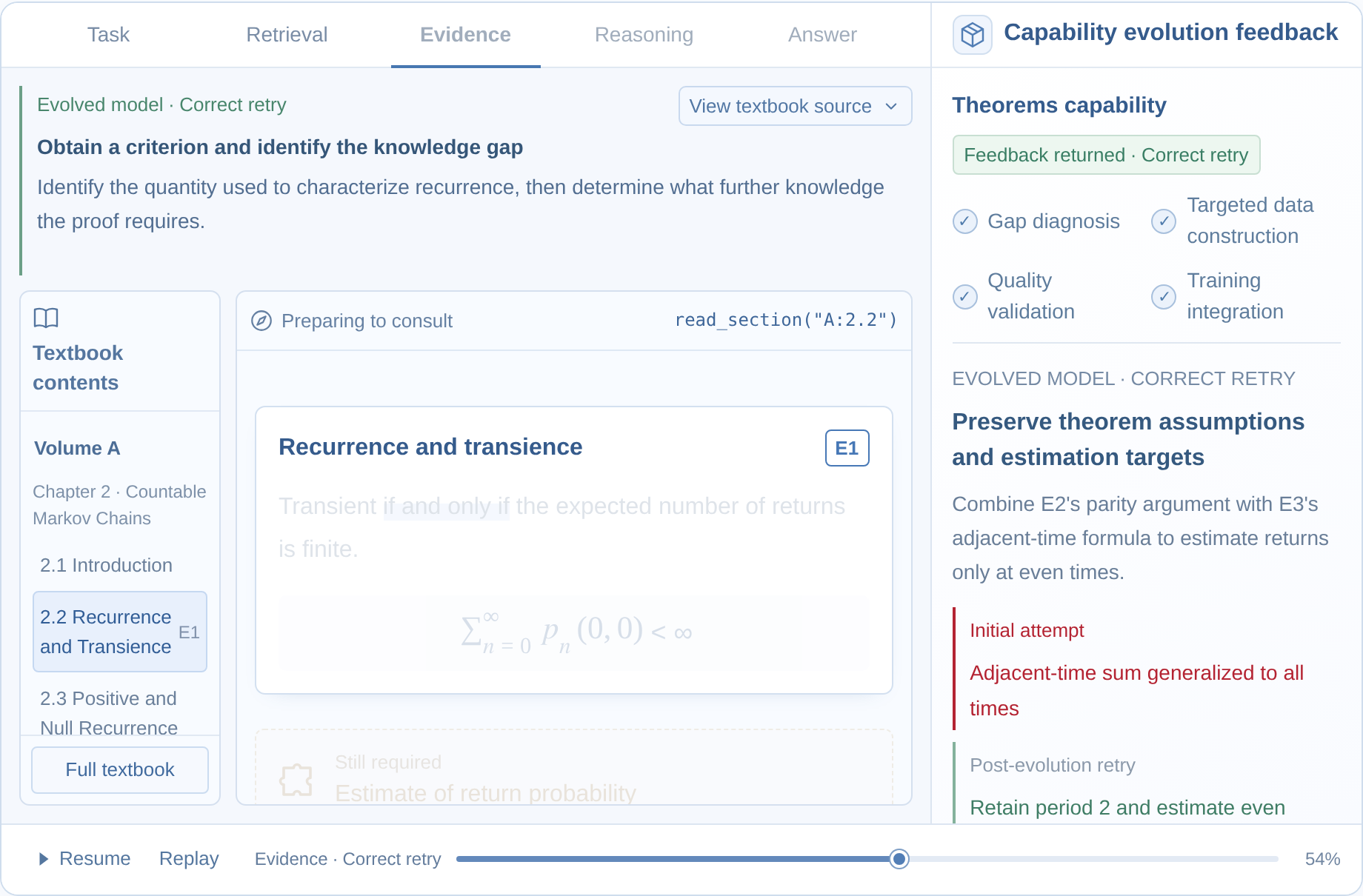}
        \caption{Evidence: period-2 parity restored.}
        \label{fig:case1-stage2}
    \end{subfigure}
    \par\vspace{3pt}
    \begin{subfigure}[t]{0.47\textwidth}
        \centering
        \includegraphics[width=\linewidth]{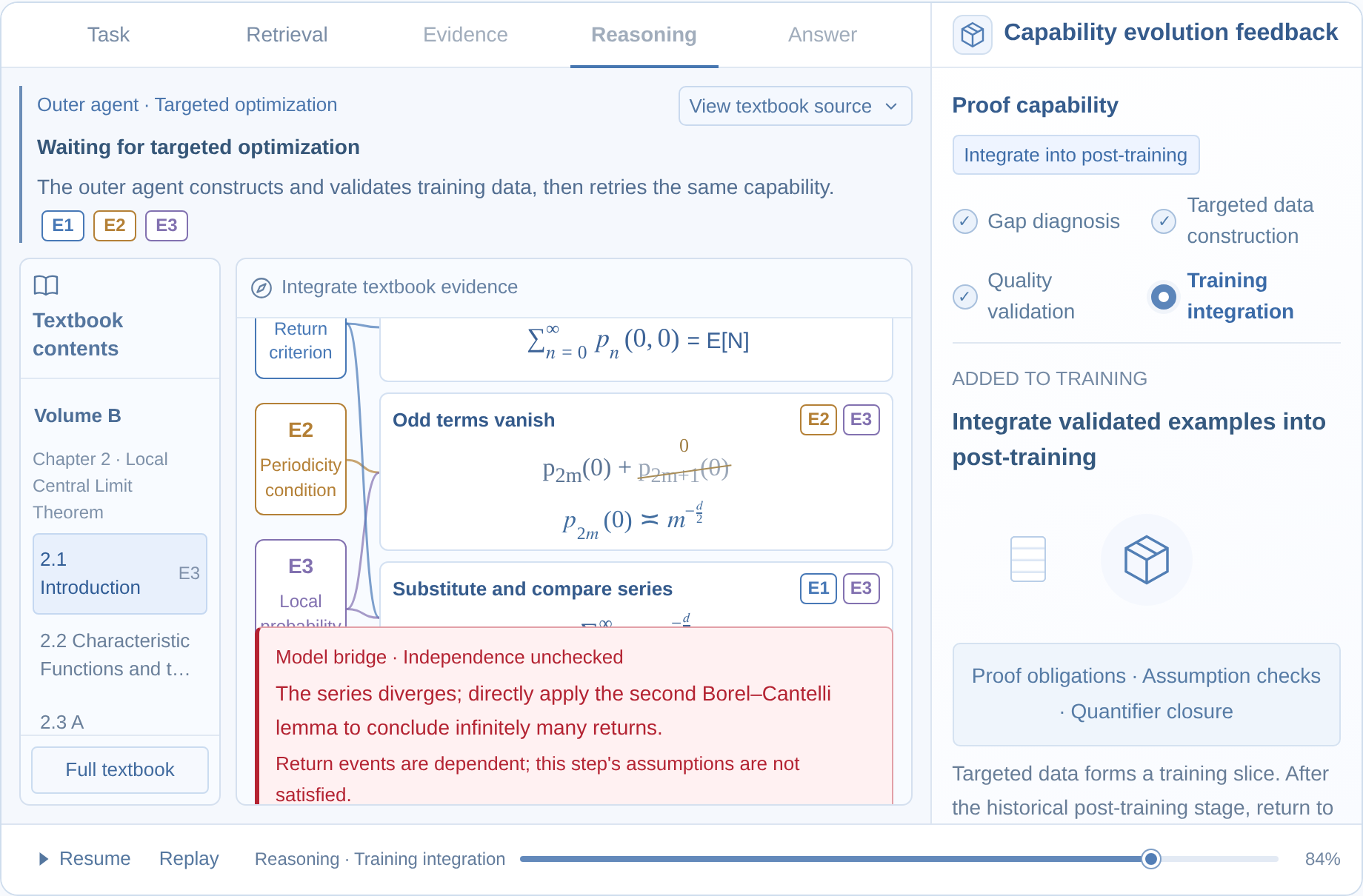}
        \caption{Reasoning: Borel--Cantelli gap diagnosed.}
        \label{fig:case1-stage3}
    \end{subfigure}
    \hspace{8pt}
    \begin{subfigure}[t]{0.47\textwidth}
        \centering
        \includegraphics[width=\linewidth]{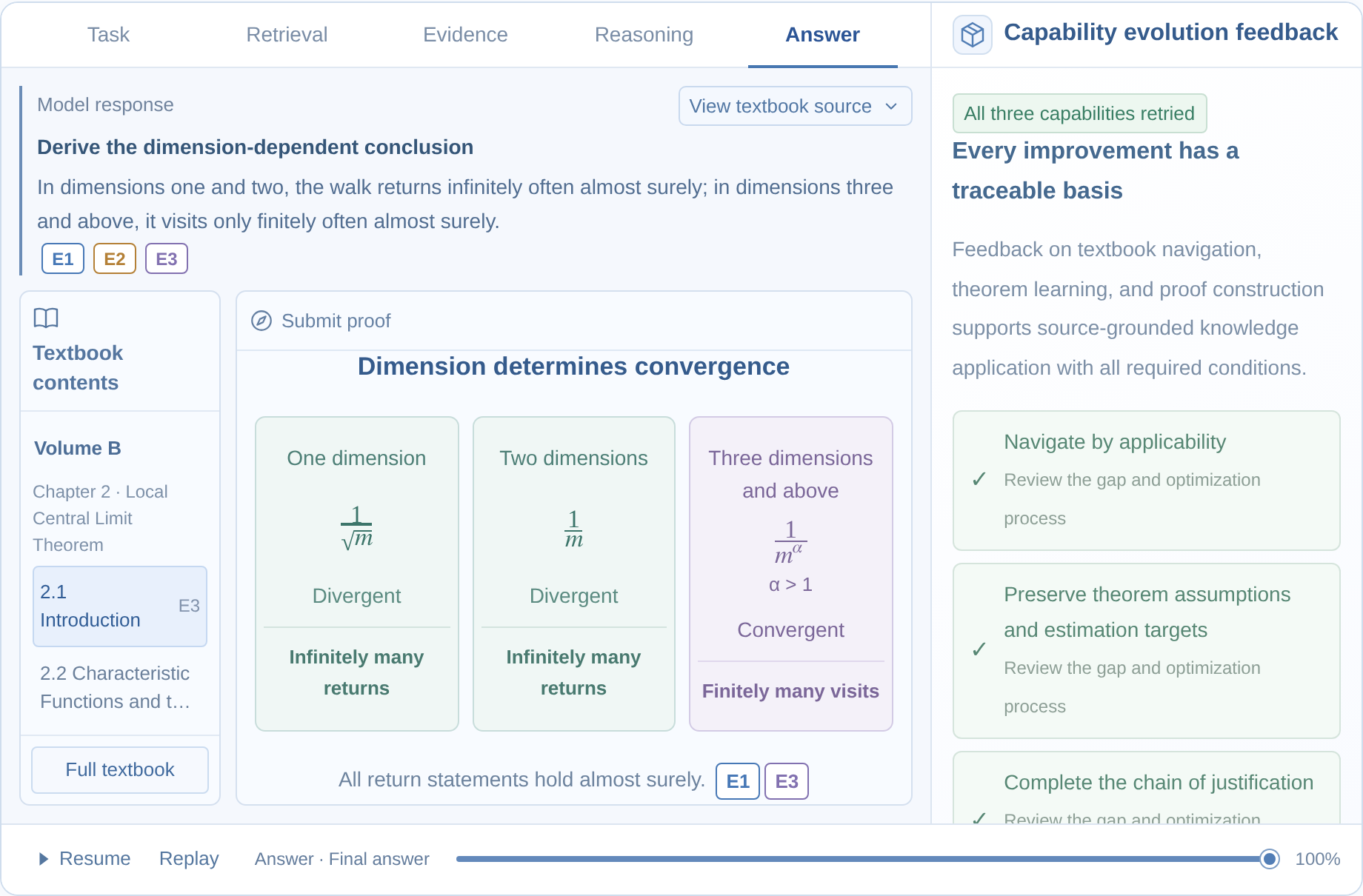}
        \caption{Answer: closed recurrence proof.}
        \label{fig:case1-stage4}
    \end{subfigure}
    \caption{\textbf{Case Study 1: Mathematical textbook navigation and theorem
    application.} Original English interface captures arranged in a $2 \times 2$ grid
    across Retrieval, Evidence, Reasoning, and Answer, pairing the task-side trace
    (left) with the \projectname{} capability evolution feedback panel (right).}
    \label{fig:case-book-navigation}
\end{figure}

\subsection{Case 1: Mathematical Textbook Navigation and Theorem Application}
\label{subsec:case-book-navigation}

Mathematical textbook navigation requires a model to route through a table of contents,
preserve theorem preconditions, and bridge textbook results into a complete proof
(illustrated here by P\'olya's recurrence theorem for simple random walks on
$\mathbb{Z}^d$). Figure~\ref{fig:case-book-navigation} traces how \projectname{}
resolves three successive capability gaps. First, in \emph{scope-aware navigation}, an
early model matches the phrase ``return times'' to a finite-state Markov chain chapter,
missing that $\mathbb{Z}^d$ is countably infinite; counterfactual navigation triplets
that flip task premises and check routing changes train the model to select the
countable-state recurrence section (Vol.~A \S2.2). Second, in \emph{condition-preserving
theorem application}, the model checks mean and covariance yet drops period-2 parity,
rewriting a two-step return estimate as valid for all $n$ despite zero probability at
odd steps; premise-and-counterexample supervision restores the even-step bound
$p_{2m}(0) \asymp m^{-d/2}$. Third, in \emph{complete proof bridging}, the model
compares the power series accurately but invokes the second Borel--Cantelli lemma
without independence; training on dependent-event counterexamples (such as
$U \sim \mathrm{Unif}(0,1)$ with $A_n = \{U \le 1/n\}$) and proof-obligation checks
guides it to close the almost-sure recurrence proof via the return-time criterion and
the strong Markov property.

\subsection{Case 2: Cross-Document Evidence Synthesis and Conflict Resolution}
\label{subsec:case-cross-document}

\begin{figure}[thbp]
    \centering
    \begin{subfigure}[t]{0.47\textwidth}
        \centering
        \includegraphics[width=\linewidth]{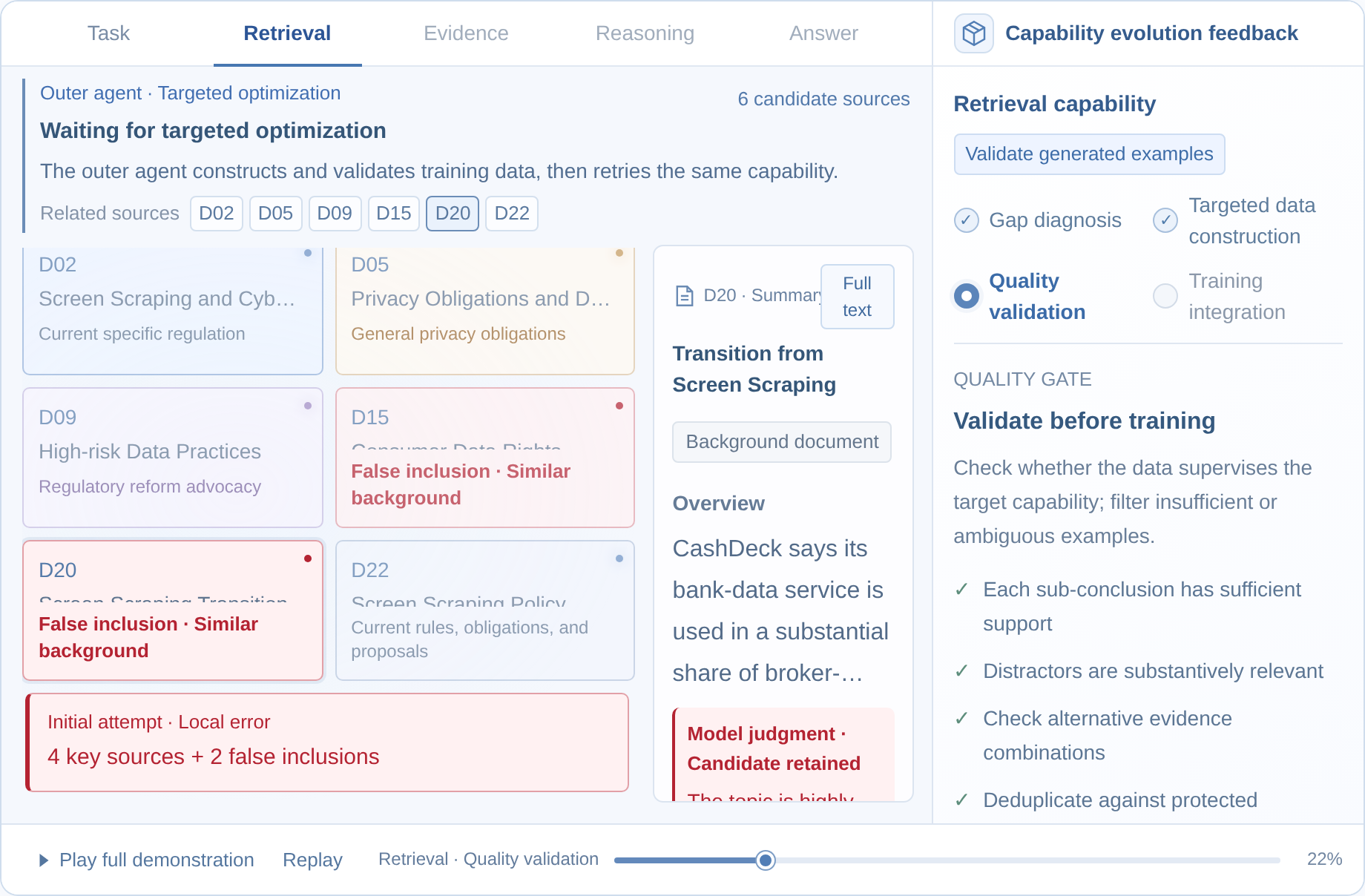}
        \caption{Retrieval: filtering redundant distractors D15 and D20.}
        \label{fig:case2-stage1}
    \end{subfigure}
    \hfill
    \begin{subfigure}[t]{0.47\textwidth}
        \centering
        \includegraphics[width=\linewidth]{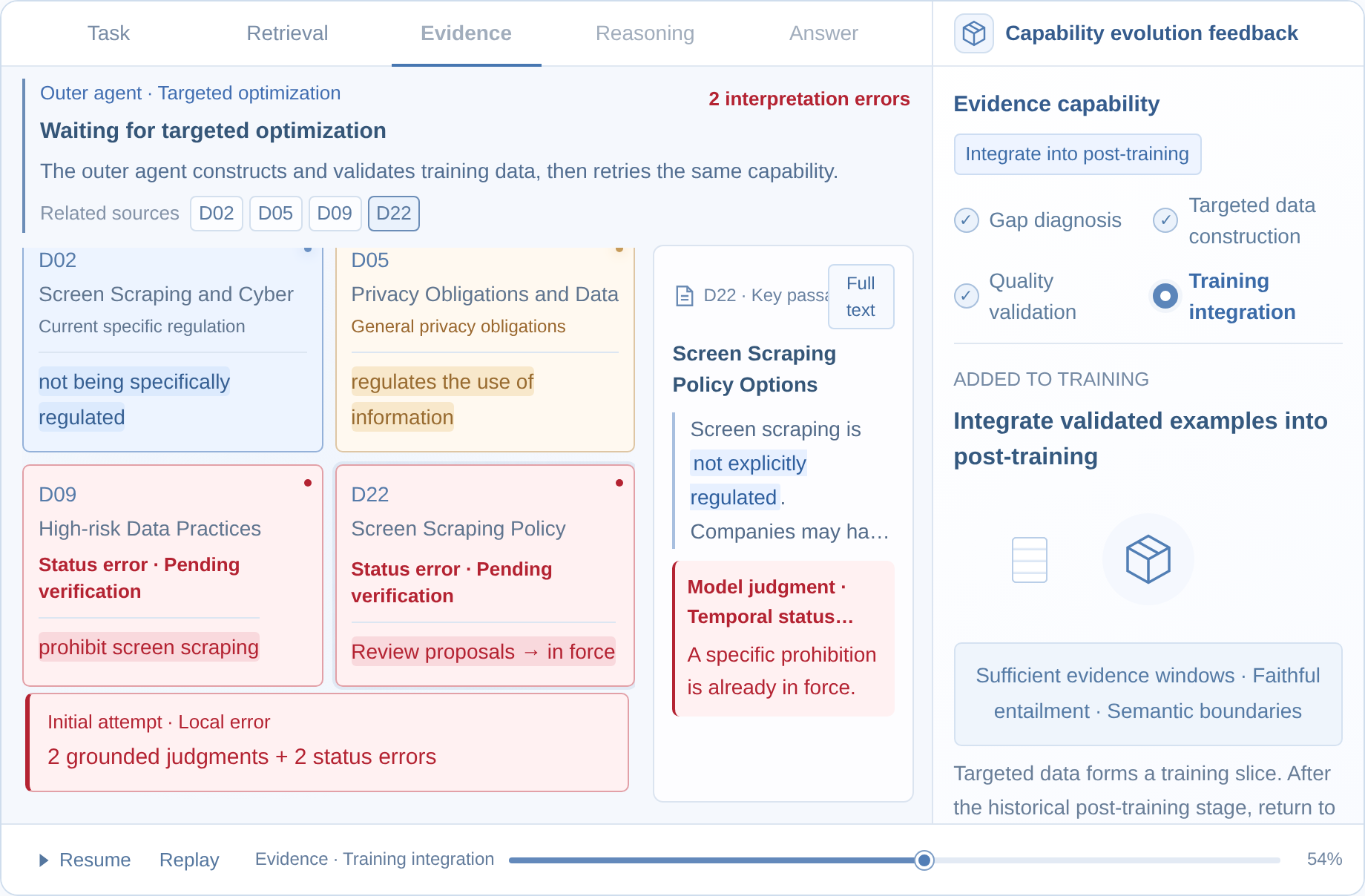}
        \caption{Evidence: preserving modal and temporal boundaries.}
        \label{fig:case2-stage2}
    \end{subfigure}
    \par\vspace{5pt}
    \begin{subfigure}[t]{0.47\textwidth}
        \centering
        \includegraphics[width=\linewidth]{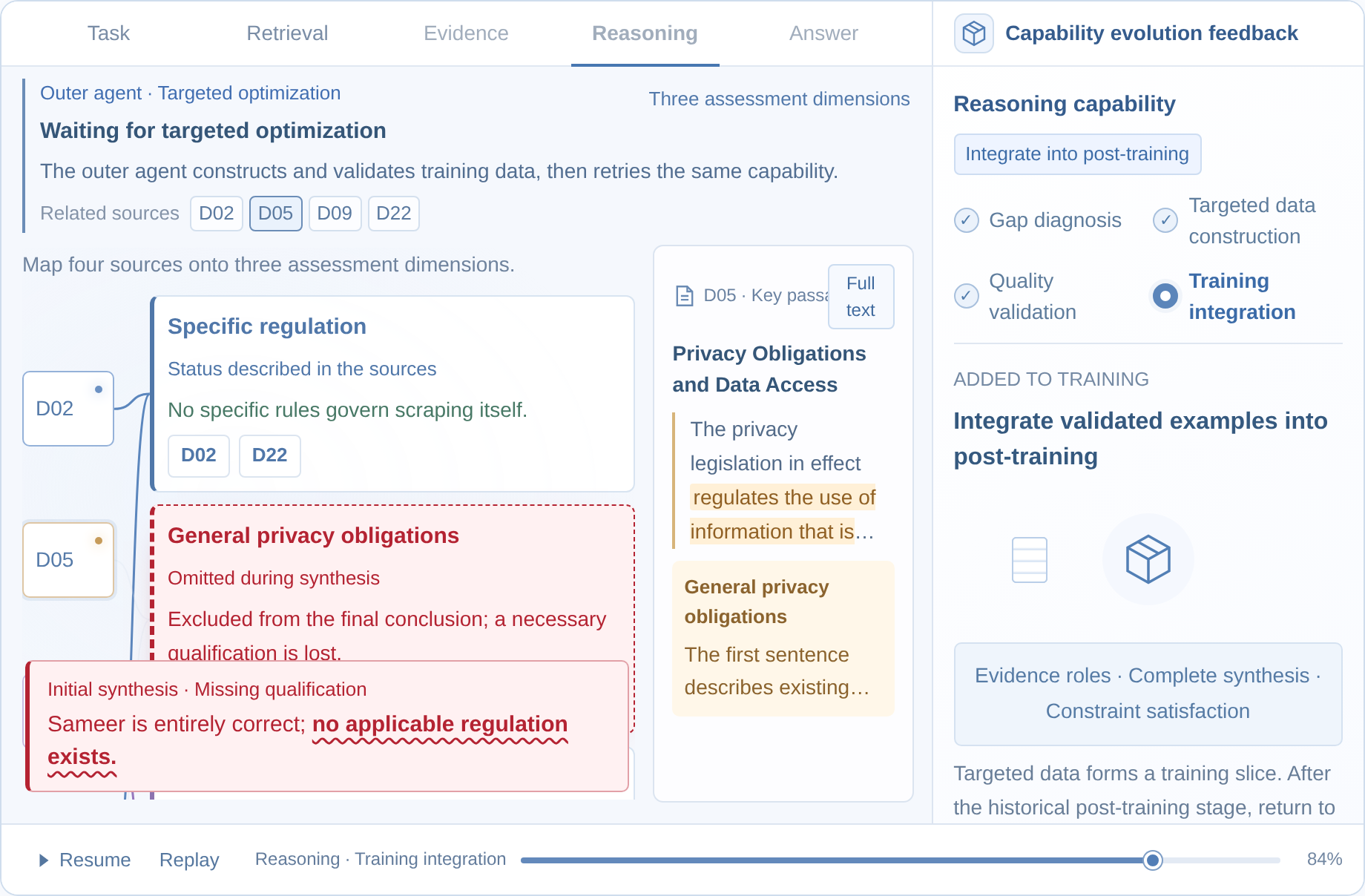}
        \caption{Reasoning: diagnosing the omitted D05 privacy caveat.}
        \label{fig:case2-stage3}
    \end{subfigure}
    \hfill
    \begin{subfigure}[t]{0.47\textwidth}
        \centering
        \includegraphics[width=\linewidth]{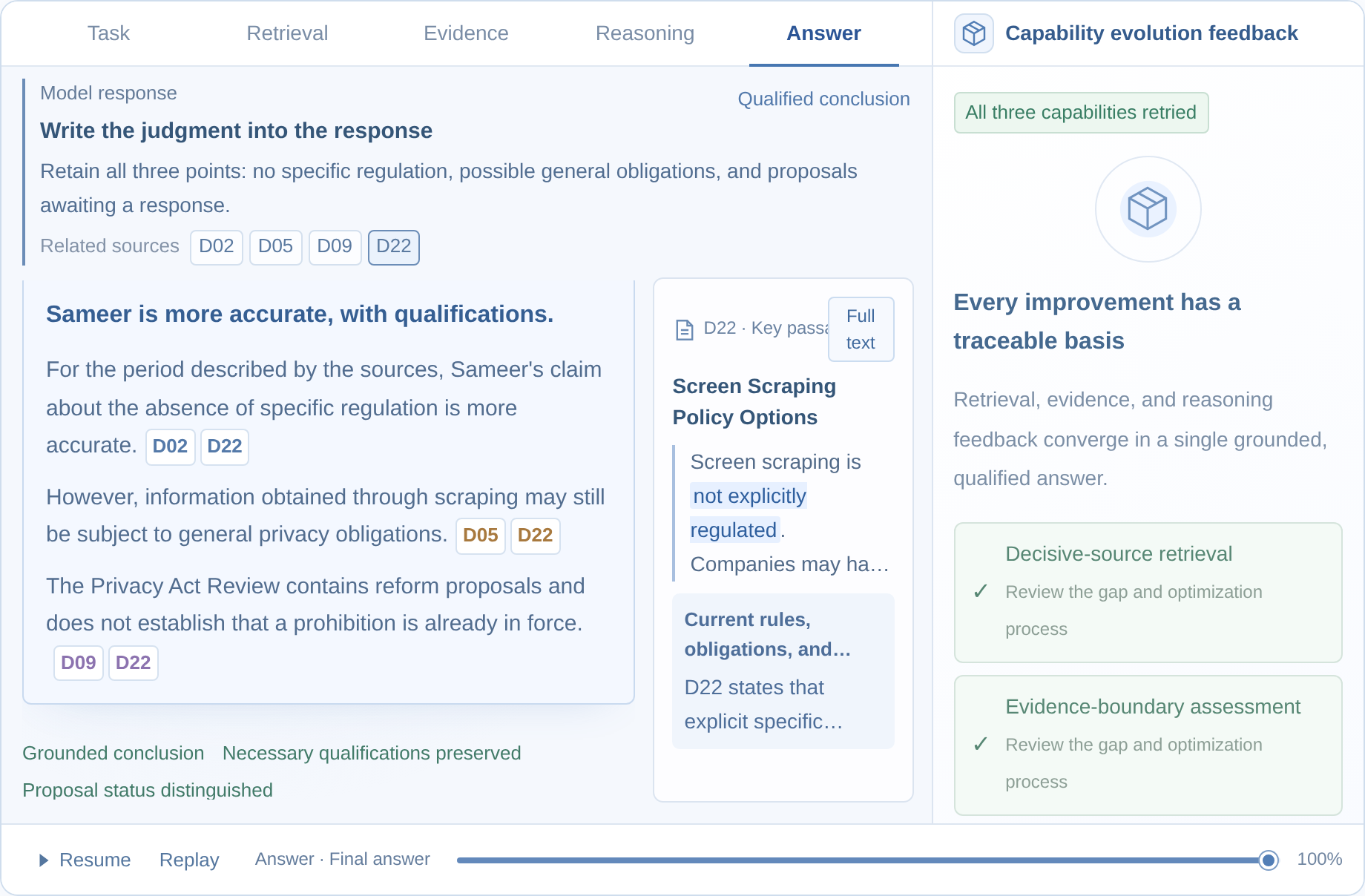}
        \caption{Answer: source-traceable synthesis with full caveats.}
        \label{fig:case2-stage4}
    \end{subfigure}
    \caption{\textbf{Case Study 2: Cross-document evidence synthesis and conflict
    resolution.} Original English interface captures arranged in a $2 \times 2$ grid
    across Retrieval, Evidence, Reasoning, and Answer, pairing the document/evidence
    trace (left) with the \projectname{} capability evolution feedback panel (right).}
    \label{fig:case-cross-document}
\end{figure}

Complex cross-document reading comprehension requires isolating decisive sources from
dozens of topically related documents, preserving modal and temporal boundaries, and
retaining all necessary caveats during synthesis. Figure~\ref{fig:case-cross-document}
shows how \projectname{} decomposes long-context comprehension into three diagnosable
gaps. First, in \emph{decisive source retrieval}, the initial model locates all four
decisive documents (D02, D05, D09, D22) but retains two topically similar background
documents (D15, D20) that do not affect the answer; multi-document hard-negative
training on minimal-sufficient evidence sets teaches it to separate evidential necessity
from topical overlap. Second, in \emph{evidence boundary grounding}, the model flattens
modal and temporal qualifiers in D09 and D22, misreading pending reform proposals as
enacted rules; boundary-sensitive entailment supervision trains it to distinguish
current legal status, general obligations, and proposed reforms. Third, in
\emph{qualified multi-document synthesis}, the model gets the primary conclusion and
proposal status right but omits the general privacy obligation supported by D05,
producing an over-absolute answer; counterfactual role-perturbation synthesis tasks
enforce complete, source-traceable integration of the main claim, mandatory caveats,
and proposal status.

\section{Conclusion}
\label{sec:conclusion}

We presented \projectname{} 1.0, an open-source framework for self-evolving
post-training, together with its 35B-scale instantiation, Sage-Evolve-35B-A3B. The framework
centers on a dual loop of model optimization and dynamic capability observation:
Sage Atlas organizes evaluation as a fine-grained capability matrix, upgrades items when
training plateaus to surface new gaps, and relies on blackbox isolation, fixed anchors,
and versioned archival to keep observation independent and comparable across rounds.
Paired with a recoverable execution state machine, experiment-tree memory, and
cross-round harness updates, this loop yields consistent gains on Sage-Evolve-35B-A3B across
long-context, instruction-following, coding, and general benchmarks, and even as each
observation update iterates the item bank with newly replaced questions, the performance
advantage still holds.

The current release focuses on SFT-based post-training at the 35B scale. Future work
will extend \projectname{} to larger models, finer-grained capability matrices across
additional domains, broader data sources, and reinforcement learning, with the goal of
making long-horizon autonomous post-training more reliable and broadly applicable.

\section{Contributions}
\label{sec:contributions}
\addtocontents{toc}{\protect\setcounter{tocdepth}{1}}

The listing of contributors is in alphabetical order based on their last names ( $^\dagger$corresponding author):

% \subsection{Core Contributors}
Guangran Cheng, Youqing Fang, Xincong Hu, Lingkai Kong, Xintian Shen, Hanyu Sun, Yanan Sun$^\dagger$, Yinhao Tang, Yue Wu, Yicheng Xu, Lin Yang, Zhuo Zhang, Qi Zhang$^\dagger$

\addtocontents{toc}{\protect\setcounter{tocdepth}{2}}

\FloatBarrier
{\urlstyle{same}\hypersetup{urlcolor=black,linkcolor=black}\printbibliography[heading=bibintoc]}

\clearpage
\appendix

\end{document}